\documentclass[pdflatex,sn-nature]{sn-jnl}

\usepackage{graphicx}%
\usepackage{multirow}%
\usepackage{amsmath,amssymb,amsfonts}%
\usepackage{amsthm}%
\usepackage{mathrsfs}%
\usepackage[title]{appendix}%
\usepackage{xcolor}%
\usepackage{textcomp}%
\usepackage{manyfoot}%
\usepackage{booktabs}%
\usepackage{algorithm}%
\usepackage{algorithmicx}%
\usepackage{algpseudocode}%
\usepackage{listings}%
\usepackage{lineno}

\renewcommand{\appendixname}{SI}
\newcommand{\appendixsectionformat}{\renewcommand{\thesection}{\arabic{section}}}
\newcommand{\appendixsubsectionformat}{\renewcommand{\thesubsection}{SI \arabic{section}.\Alph{subsection}}}
\newcommand{\appendixfigureformat}{\renewcommand{\thefigure}{S\arabic{figure}}\renewcommand{\theHfigure}{S\arabic{figure}}}
\newcommand{\appendixtableformat}{\renewcommand{\thetable}{S\arabic{table}}\renewcommand{\theHtable}{S\arabic{table}}}
\newcommand{\appendixequationformat}{\renewcommand{\theequation}{S\arabic{equation}}\renewcommand{\theHequation}{S\arabic{equation}}}

\usepackage{hyperref}
\usepackage{bookmark}
\usepackage{url}

\usepackage{nicefrac} 
\usepackage{adjustbox}
\usepackage{dsfont}
\usepackage{makecell}
\usepackage{microtype}
\usepackage{tabularx}
\usepackage{xspace}
\usepackage{lmodern}
\usepackage{anyfontsize}
\usepackage[T1]{fontenc}
\usepackage{multicol}

\begin{document}

\title[Article Title]{Context-induced functional states configure flexible computation in large language models}

\author[1,2]{\fnm{Ningyu} \sur{Xu}} \email{nyxu22@m.fudan.edu.cn}

\author[1,3]{\fnm{Xuanjing} \sur{Huang}}\email{xjhuang@fudan.edu.cn}

\author*[1,4]{\fnm{Xipeng} \sur{Qiu}}\email{xpqiu@fudan.edu.cn}

\affil[1]{\orgdiv{College of Computer Science and Artificial Intelligence}, \orgname{Fudan University}, \orgaddress{\state{Shanghai}, \country{China}}}

\affil[2]{\orgdiv{Institute of Modern Languages and Linguistics}, \orgname{Fudan University},  \orgaddress{\state{Shanghai}, \country{China}}}

\affil[3]{\orgdiv{Institute of Trustworthy Embodied Artificial Intelligence, Fudan University}, \orgaddress{\state{Shanghai}, \country{China}}}

\affil[4]{\orgdiv{Shanghai Innovation Institute}, \orgaddress{\state{Shanghai}, \country{China}}}

\abstract{
Flexible behavior requires neural systems to dynamically configure computation in response to changing contexts. Research on human cognition has identified representational properties critical for such flexibility, yet how abstract task information inferred from context becomes functionally organized to guide subsequent processing remains unclear. Large language models (LLMs) also exhibit context-dependent flexibility, raising questions about whether and how they achieve such functional organization, and what they might reveal about the computational principles underlying flexible cognition. Here, we identify a context-induced, functionally effective internal state in a pretrained LLM, enabling us to investigate its formation, organization, and computational roles. This state emerges at an intermediate stage of processing, and its organization becomes increasingly consistent across contexts as evidence about the task accumulates. Within this state, task-associated activity shared across queries and structured, task-conditioned query variation play partially dissociable yet complementary computational roles. Crucially, selective manipulation of the state can redirect predictions by reconfiguring the subsequent processing of the same query according to an alternative task. Together, these findings support a functional-state framework for flexible computation without parameter updates. Parallels with representational properties identified in human cognition suggest potentially shared organizational principles underlying flexible computation in biological and artificial neural systems.
}

\maketitle

\section{Introduction}
\label{sec:intro}

Cognitive flexibility is a hallmark of human intelligence, enabling rapid adaptation to changing tasks and environments with limited experience or feedback~\citep{uddin_cognitive_2021, badre_cognitive_2025}. Central to this flexibility is the capacity to draw inferences from contextual experience and use them to guide the processing of incoming information. In everyday conversation, for instance, we may infer a speaker's intentions from a few exchanges and use this understanding to interpret subsequent remarks. The same words may thus be interpreted as sincere praise in one context and sarcasm in another.

How does contextual experience give rise to this kind of flexible behavior? Research on contextual inference and cognitive control offers complementary perspectives on this question. Contextual inference enables people to infer latent task structure from observations and feedback and generalize previously acquired knowledge to new situations~\citep{heald_computational_2023, heald_contextual_2023, vaidya_abstract_2022}. Cognitive control draws on internal representations of tasks and goals to guide information processing, allowing the same inputs to elicit different responses depending on context~\citep{miller_integrative_2001, mante_context_2013, vaidya_abstract_2022}. Importantly, inference and control can place different demands on how task-relevant information is represented and organized~\citep{vaidya_abstract_2022, badre_cognitive_2025}. Whereas inference benefits from abstract representations that capture shared structure across experiences, effective control requires that inferred information be organized to guide context-dependent computation. Specifically, neural representations must support the selective processing of task-relevant information~\citep{mante_context_2013, liu_flexible_2024}, be sufficiently separable to enable distinct task-dependent computations~\citep{rigotti_importance_2013}, and maintain an organization stable enough for reliable downstream readout~\citep{kikumoto_transient_2024}. 

Flexible behavior therefore depends both on what information is inferred from context and on how that information is organized within neural activity~\citep{badre_dimensionality_2021, dubreuil_role_2022, wakhloo_neural_2026}. While previous studies have identified representational properties that support inference or control, the mechanisms linking these two processes remain incompletely understood~\citep{vaidya_abstract_2022, badre_cognitive_2025}. In particular, how does contextual experience give rise to functionally organized neural activity, and how does this organization configure subsequent computation?

Recent advances in large language models (LLMs) provide an opportunity to investigate this question in a distinct class of neural systems. Through large-scale language pretraining, these models acquire the capacity to adapt to diverse tasks from limited contextual experience without updating their parameters, a phenomenon known as in-context learning (ICL)~\citep{brown_language_2020, lampinen_broader_2025}. In demonstration-based ICL, models must infer the relevant task from preceding examples and use this inference to guide the processing of a new query. This setting allows contextual evidence, task identity, and query inputs to be systematically varied, both independently and jointly. Open-weight LLMs further allow internal activity and computational components to be examined and selectively manipulated across successive stages of computation, making them experimentally tractable systems for investigating the mechanisms underlying context-dependent computation.

\begin{figure}[t!]
\centering
\includegraphics[width=\textwidth]{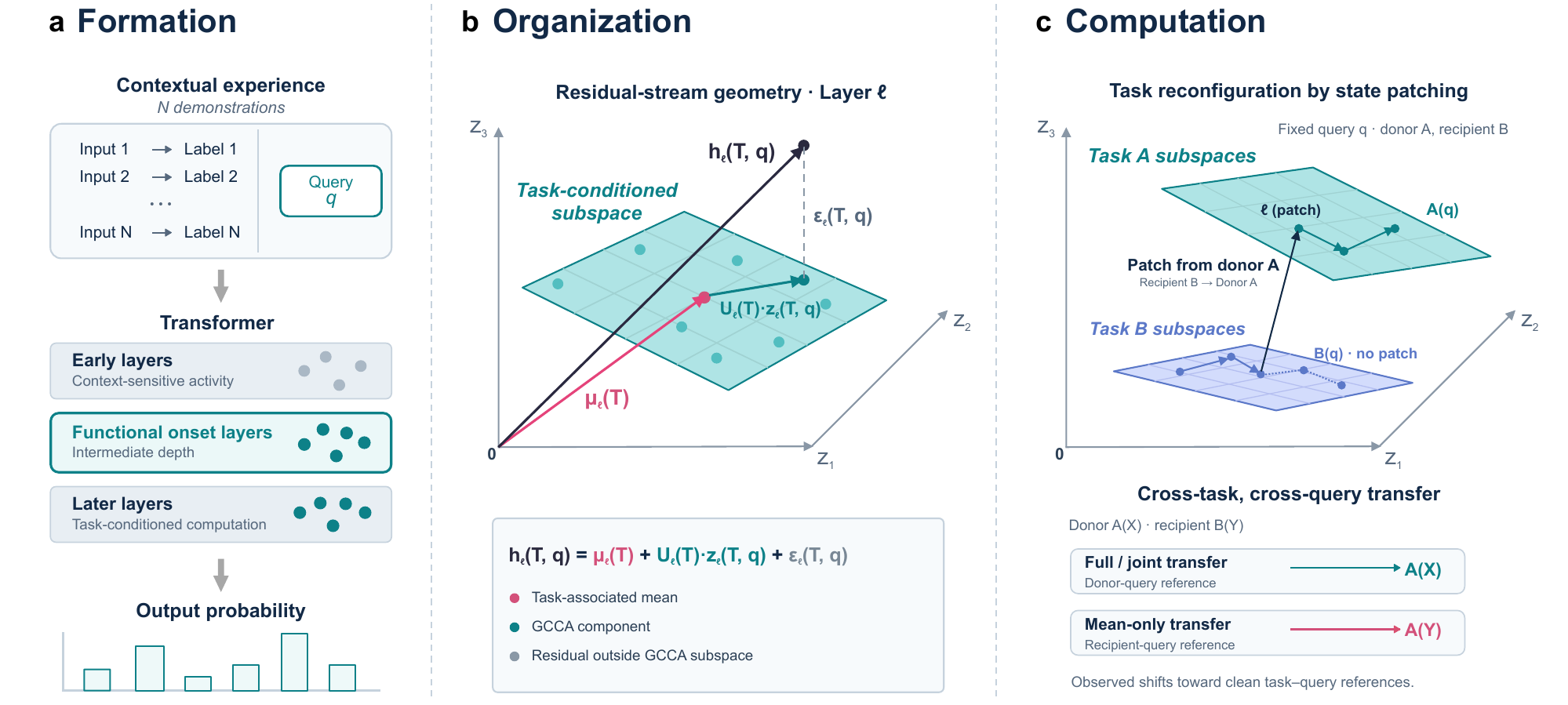}
\caption{Formation, organization, and computational roles of context-induced functional states.
\textbf{a}, A Transformer-based LLM is presented with $N$ input--label demonstrations specifying a task, followed by a query. Layer-wise analyses and interventions target residual-stream activity at the final query delimiter to examine when a functionally effective state emerges and how it supports subsequent prediction.
\textbf{b}, At layer $\ell$, activity $\mathbf{h}_{\ell}(T,q)$ for query $q$ within a fixed demonstration context specifying task $T$ is decomposed into the mean across queries, $\boldsymbol{\mu}_{\ell}(T)$; centered activity within a subspace identified by generalized canonical correlation analysis (GCCA), $\mathbf{U}_{\ell}(T)\mathbf{z}_{\ell}(T,q)$; and the remaining centered activity, $\boldsymbol{\varepsilon}_{\ell}(T,q)$. Here, $\mathbf{U}_{\ell}(T)$ is an orthonormal basis for the selected subspace, and $\mathbf{z}_{\ell}(T,q)$ gives the query's coordinates within it. The plane depicts the subspace translated by the mean.
\textbf{c}, State transfer tests how internal activity configures subsequent computation. Upper, transfer from donor task $A$ to recipient task $B$, with query $q$ held fixed, can redirect predictions from $B(q)$ toward $A(q)$. Lower, for donor task $A$ with query $X$ and recipient task $B$ with query $Y$, full-state or joint mean-and-subspace transfer can shift downstream activity toward the clean $A(X)$ reference, whereas mean-only transfer can shift it toward $A(Y)$. 
}
\label{fig:overview}
\end{figure}

Here, we combine layer-wise representational analyses with targeted causal interventions in open-weight LLMs to investigate how contextual experience configures subsequent neural computation. We first examine whether and when context-induced activity becomes sufficient to support task-dependent predictions, even without continued access to the preceding context (Fig.~\ref{fig:overview}a). We then characterize the functional organization of this state by examining the respective contributions of task-associated activity shared across queries and structured, task-conditioned query variation, and investigate how contextual evidence shapes this organization and its functional efficacy (Fig.~\ref{fig:overview}b). Finally, by transferring internal states and selected components across tasks and queries, we investigate how they reconfigure downstream processing and task-dependent predictions (Fig.~\ref{fig:overview}c). Our findings support a functional-state framework for flexible computation in which context-induced internal states jointly embody the configuration of computation and the information being processed under that configuration. This framework offers a mechanistic bridge between contextual inference and cognitive control, opening avenues for investigating potentially shared computational principles across neural systems.

\section{Results}
\label{sec:results}

\subsection{A context-induced state becomes functionally effective during inference}
\label{sec:results-transition}

\begin{figure}[t!]
\centering
\includegraphics[width=\textwidth]{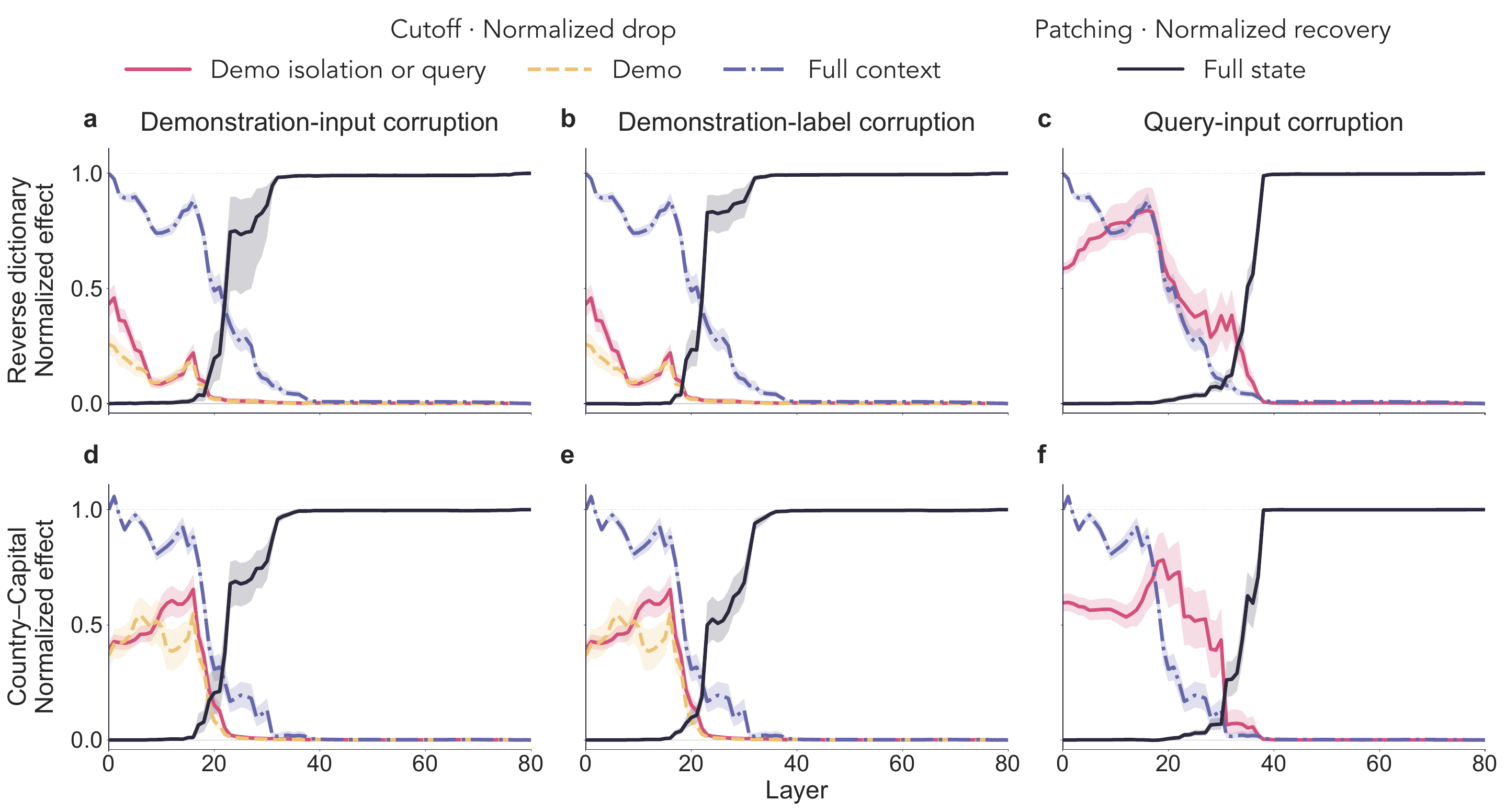}
\caption{A context-induced state becomes functionally effective by mid-depth. \textbf{a--f}, Context cutoff and full-state activation patching in Llama~3.1~70B with 24 demonstrations for the English reverse dictionary (\textbf{a--c}) and Country--Capital (\textbf{d--f}) tasks. Context cutoff restricted attention in clean runs in all layers after the indicated depth (x-axis). Full-context cutoff (purple) blocked attention from the final prompt delimiter to demonstrations and preceding query
tokens. Demonstration cutoff (yellow) blocked attention from the delimiter to demonstrations, whereas demonstration isolation (rose) additionally blocked attention from query positions to demonstrations (\textbf{a}--\textbf{b}, \textbf{d}--\textbf{e}). Query cutoff (rose) blocked attention from the delimiter to preceding query tokens (\textbf{c}, \textbf{f}). Drops in the expected label's log probability relative to the clean baseline were normalized by the drop under full-context cutoff from depth~0 (y-axis). Full-state patching (black) restored clean residual-stream activity at the delimiter at the indicated depth in runs with corrupted demonstration inputs (\textbf{a}, \textbf{d}), demonstration labels (\textbf{b}, \textbf{e}), or query inputs (\textbf{c}, \textbf{f}). Recovery of the expected label's log probability was normalized by the clean--corrupted gap (y-axis). Results are averaged across five independently sampled demonstration contexts. Shaded bands denote pointwise 95\% bootstrap confidence intervals based on 10,000 crossed resamples of contexts and queries.}
\label{fig:transition}
\end{figure}

We first asked whether and when LLMs integrate contextual information into an internal state that can guide subsequent computation. To address this question, we examined whether task-dependent predictions could be preserved without continued access to the preceding context.

For each in-context learning task, we presented our primary model, Llama-3.1~70B, with 24 input--label demonstrations followed by a query ending in a delimiter. At each depth, full-context cutoff blocked attention from the final delimiter to all preceding demonstration and query tokens throughout the remaining layers. The resulting drop in the expected label's log probability was normalized by the drop under full-context cutoff throughout the network (\textit{Materials and Methods}~\ref{sec:methods-context-cutoff}). The effect of full-context cutoff generally declined with depth. By layer~40, the mean normalized drop had fallen to 0.86\% (95\% CI: 0.44\% to 1.29\%) for the English reverse dictionary task and 0.29\% (95\% CI: 0.10\% to 0.51\%) for Country--Capital inference, and remained below 1\% at all subsequent depths in both tasks (Fig.~\ref{fig:transition}). 

Demonstrations provide evidence about the task to be performed, whereas the query specifies the input to be processed. We next asked whether dependence on continued access to these two sources of contextual information diminished at similar stages of processing. Blocking attention from the delimiter to demonstrations yielded a mean normalized drop below 1\% from layers~29 and~25 onward in reverse dictionary and Country--Capital, respectively (Fig.~\ref{fig:transition}a--b,d--e). To prevent continued demonstration access through other query positions, we additionally blocked attention from all query positions to demonstrations (demonstration isolation). While this broader cutoff produced larger drops at earlier depths, its effect similarly diminished, with the mean normalized drop remaining below 1\% from layers~29 and~27 onward, respectively. By comparison, blocking attention from the delimiter to preceding query tokens yielded a mean normalized drop below 1\% from layer~38 onward in both tasks (Fig.~\ref{fig:transition}c,f). Thus, dependence on different sources of contextual information diminished at distinct stages of processing, and by mid-depth, task-dependent predictions required little further access to the preceding context.

We then used full-state activation patching to test whether the clean delimiter state itself could restore predictions disrupted by contextual corruption. At each depth, we transplanted the clean delimiter state into matched runs with corrupted demonstration inputs, demonstration labels, or query inputs, and normalized recovery by the clean--corrupted gap in the expected label's log probability (\textit{Materials and Methods}~\ref{sec:methods-causal-mediation-analysis}). Recovery followed distinct depth profiles under demonstration and query corruption, consistent with the differences observed under selective cutoff. Under demonstration-input or demonstration-label corruption, recovery increased markedly over layers~20--30. Averaged across these two conditions, recovery at layer~36 reached 99.11\% (95\% CI: 98.64\% to 99.60\%) for reverse dictionary and 99.26\% (95\% CI: 98.61\% to 100.01\%) for Country--Capital (Fig.~\ref{fig:transition}a--b,d--e). Under query-input corruption, recovery rose sharply after layer~30, reaching 98.92\% (95\% CI: 98.44\% to 99.32\%) and 99.83\% (95\% CI: 99.56\% to 99.98\%), respectively, at layer~38 (Fig.~\ref{fig:transition}c,f). Near-complete recovery persisted through later layers. Other tasks also showed near-complete full-state recovery by layer~40 across all three corruption conditions. Together, these complementary interventions indicate that, by mid-depth, task-relevant contextual information has been integrated into a functionally effective internal state that causally supports task-dependent predictions even when further access to the preceding context is blocked or the context itself is corrupted.

\subsection{The context-induced state is organized into functionally distinct components}
\label{sec:results-organization}

\begin{figure}[t!]
\centering
\includegraphics[width=\textwidth]{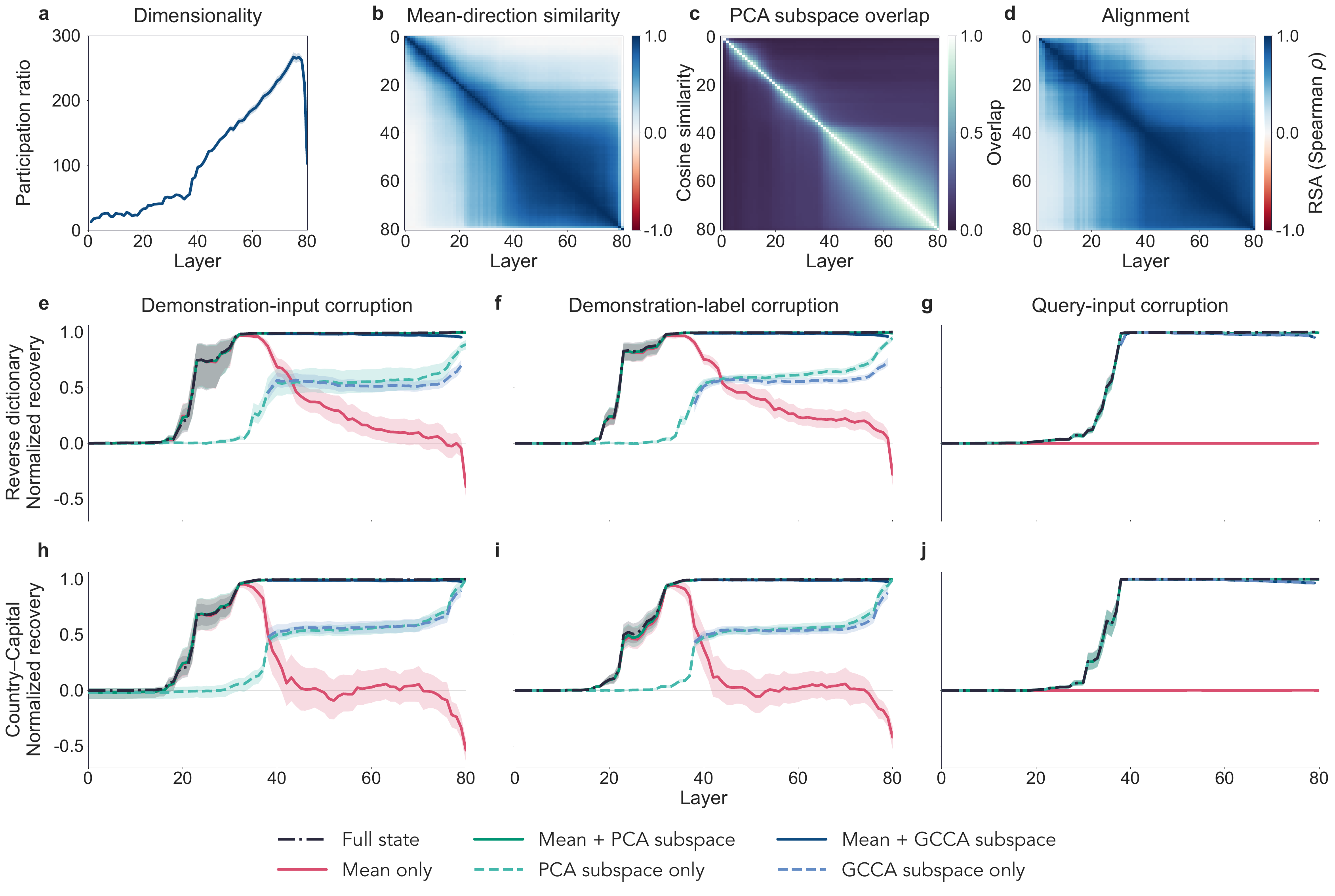}
\caption{The context-induced state is organized into functionally distinct components. \textbf{a--d}, Cross-layer organization of residual-stream activity in Llama-3.1~70B with 24 demonstrations in the reverse dictionary task. \textbf{a}, Effective dimensionality of centered query-dependent activity, measured by the participation ratio (y-axis) across layers (x-axis). \textbf{b}, Pairwise cosine similarity of query-averaged  mean activity across layers. \textbf{c}, Pairwise overlap between layer-specific PCA subspaces accounting for 95\% of query-dependent variance. \textbf{d}, Cross-layer alignment of query representational geometry, measured by representational similarity analysis (RSA; Spearman's $\rho$) of centered activity projected into the layer-specific PCA subspaces. Both axes in \textbf{b--d} index layers.
\textbf{e--j}, Activation patching in Llama-3.1~70B with 24 demonstrations for the English reverse dictionary (\textbf{e--g}) and Country--Capital (\textbf{h--j}) tasks. The demonstration inputs (\textbf{e}, \textbf{h}), demonstration labels (\textbf{f}, \textbf{i}), or query inputs (\textbf{g}, \textbf{j}) were corrupted. At each layer (x-axis), patching restored the query-averaged mean alone (red), or centered query-dependent activity within PCA (green) or GCCA (blue) subspaces, either alone (dashed) or jointly with the mean (solid). Full-state restoration (black) is shown for comparison. GCCA identified query-dependent structure shared across middle-to-late layers through layer-specific linear projections. Recovery of the expected label's log probability was normalized by the clean--corrupted gap (y-axis).  Shaded bands denote pointwise 95\% bootstrap confidence intervals based on 10,000 resamples, with resampling of contexts in \textbf{a} and crossed resampling of contexts and queries in \textbf{e--j}.}
\label{fig:organization}
\end{figure}

The different recovery profiles under demonstration and query corruption raised the possibility that the context-induced state comprises functionally distinct components. To characterize how this state was organized, we first distinguished query-general activity from variation associated with individual queries. Within each demonstration context, we decomposed residual-stream activity at the final query delimiter into a mean across queries and centered query-dependent variation (\textit{Materials and Methods}~\ref{sec:methods-representation}). The effective dimensionality of query-dependent variation, quantified by the participation ratio, increased markedly around layers 36--40 and continued to rise through much of later processing before declining at the final layer (Fig.~\ref{fig:organization}a). Mean directions showed broad alignment across middle-to-late layers, measured by cosine similarity (Fig.~\ref{fig:organization}b). PCA subspaces accounting for 95\% of query-dependent variance also showed greater cross-layer overlap following the transition (Fig.~\ref{fig:organization}c). Representational similarity analysis (RSA) of centered activity projected onto the PCA subspaces further revealed increased cross-layer agreement in the relational structure among queries (Fig.~\ref{fig:organization}d). These observations indicate that the emergence of functional efficacy was accompanied by a change in representational organization toward higher-dimensional query-dependent variation and greater cross-layer consistency.

The increased cross-layer consistency motivated us to examine whether shared query-dependent structure could be recovered across layers despite ongoing transformations of the internal state. To this end, we applied generalized canonical correlation analysis (GCCA) to centered activity across middle-to-late layers (\textit{Materials and Methods}~\ref{sec:methods-representation}). GCCA identified shared query-related structure through layer-specific linear projections, while the corresponding residual-stream subspaces continued to change with depth. Near the functional transition (layers~38--40), the mean squared projection of the PCA directions onto the corresponding GCCA subspaces was 0.843 (95\% CI: 0.842 to 0.844), linking the dominant query-dependent variation at this stage to structure linearly recoverable across subsequent layers.

We then tested whether this representational organization was functionally relevant to prediction. Using the same activation-patching framework, we restored the clean query-averaged mean, centered activity within either the PCA or GCCA subspace, or both (\textit{Materials and Methods}~\ref{sec:methods-causal-mediation-analysis}). Under demonstration-input or demonstration-label corruption, mean-only restoration became effective around layers~20--30 and approached the full-state effect near layer~36 (Fig.~\ref{fig:organization}e--f,h--i). Averaged across the two corruption conditions, mean-only restoration at layer~36 recovered 96.19\% (95\% CI: 94.54\% to 97.66\%) of the clean--corrupted log-probability gap for reverse dictionary and 87.19\% (95\% CI: 61.66\% to 102.87\%) for Country--Capital. Its effect subsequently declined and became negative at the final layer in both tasks. 

In contrast, recovery of the centered PCA component increased sharply around layers~36--40 and remained at approximately half of the clean--corrupted gap through much of middle-to-late processing. Recovery increased again after around layer~70, approaching the full-state restoration effect at the final layer. Restoration of the centered GCCA component exhibited a similar profile over its measured range (layers~38--79), with slightly weaker recovery than that of the PCA component in the last several layers (Fig.~\ref{fig:organization}e--f,h--i). Joint restoration of the mean and either subspace component closely tracked full-state recovery across their respective layer ranges. At layer~38, joint restoration of the mean and GCCA component recovered 98.54\% (95\% CI: 97.94\% to 99.08\%) for reverse dictionary and 97.91\% (95\% CI: 90.75\% to 100.37\%) for Country--Capital, averaged across the two corruption conditions.

Under query-input corruption, mean-only restoration produced little recovery, whereas restoring either centered subspace component alone closely tracked full-state recovery over the corresponding layers (Fig.~\ref{fig:organization}g,j). Similar patterns were observed across additional tasks. Together, these findings reveal a depth-dependent functional organization of the context-induced state, in which query-general activity and structured query-dependent variation make partially dissociable but complementary contributions to task-dependent prediction.

\subsection{Contextual evidence shapes the organization and efficacy of the functional state}
\label{sec:results-evidence}

\begin{figure}[t!]
\centering
\includegraphics[width=\textwidth]{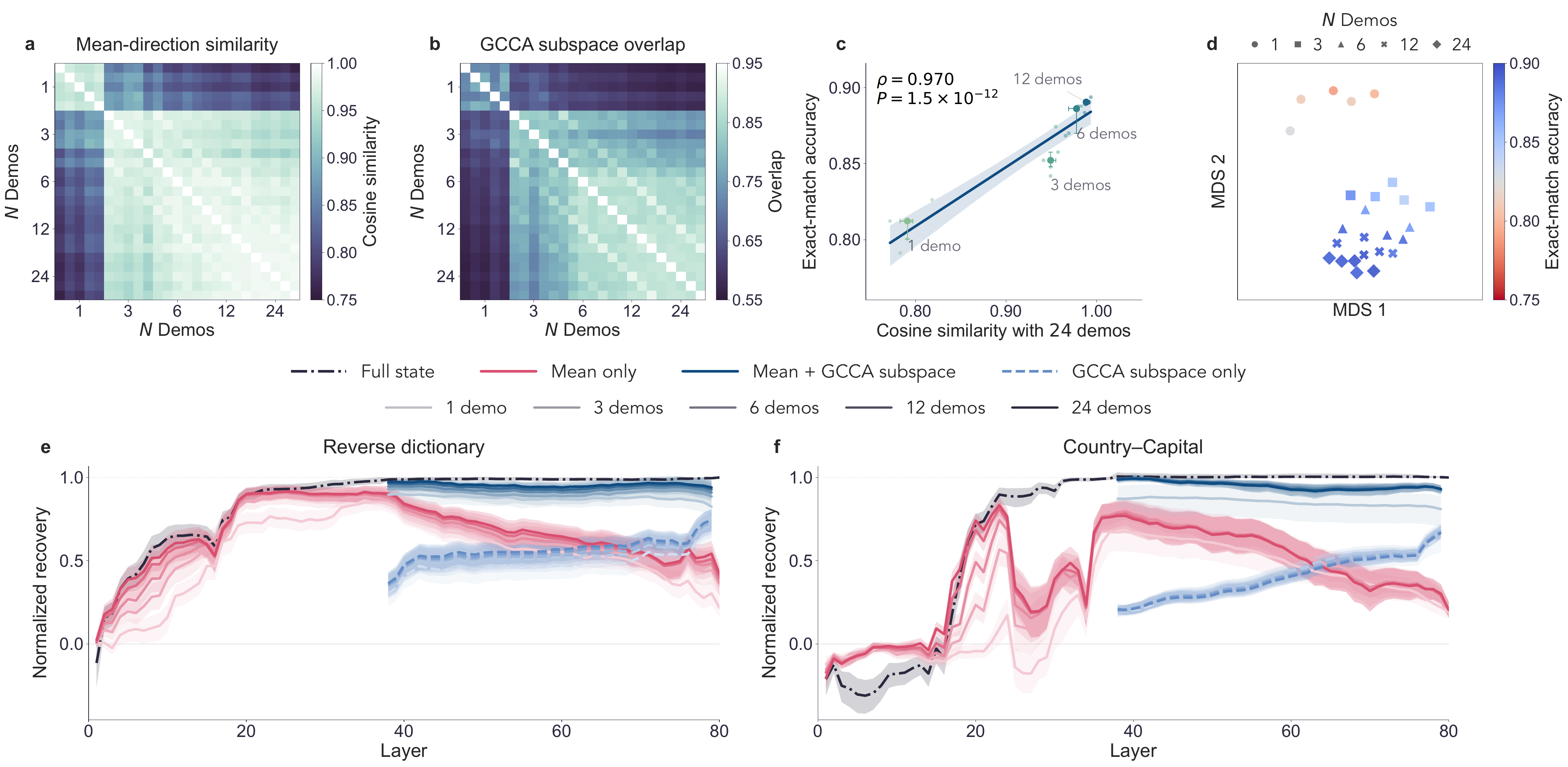}
\caption{The functional state becomes more consistent across contexts and more effective in supporting task-dependent predictions as contextual evidence accumulates. \textbf{a--b}, Pairwise cosine similarity of query-general mean activity (\textbf{a}) and overlap of GCCA-derived subspaces of centered query-dependent activity (\textbf{b}) across independently sampled demonstration contexts. Rows and columns are grouped by demonstration count ($N$). \textbf{c}, Relationship between cosine similarity to the mean direction formed with 24 demonstrations and exact-match accuracy. Small points represent individual contexts; larger points and error bars show medians and interquartile ranges across five runs for each $N$. The line shows a linear fit to individual context observations, with a shaded 95\% confidence interval from 10,000 multilevel bootstrap resamples accounting for context. \textbf{d} Multidimensional scaling (MDS) visualization of context-specific mean directions based on cosine-derived chord distance. Each point represents a demonstration context, with marker shape indicating demonstration count and color indicating exact-match accuracy. Panels \textbf{a--d} show results for the reverse dictionary task at layer~40, near the functional transition. \textbf{e--f}, Recovery of task-dependent predictions following layer-wise transfer of residual-stream activity from $N$-demonstration contexts to zero-demonstration prompts with matched queries, for reverse dictionary (\textbf{e}) and Country--Capital inference (\textbf{f}). Recovery (y-axis) is measured as the increase in the expected label's log probability relative to the unpatched zero-demonstration baseline, normalized by the corresponding difference between the unpatched 24- and zero-demonstration conditions. Curves indicate transfer of the full state (black), mean activity alone (red), mean and centered activity within the GCCA subspace (dark blue), or centered activity within the GCCA subspace alone (light blue). Full-state transfer is shown for 24 demonstrations only; darker shades of the remaining curves indicate larger donor demonstration counts. Curves show averages across five independently sampled demonstration contexts, with shaded bands denoting pointwise 95\% confidence intervals from 10,000 crossed bootstrap resamples of contexts and queries.}
\label{fig:context-effect}
\end{figure}

How does contextual evidence about the task shape the representational organization and functional efficacy of the context-induced state? We varied the number of demonstrations from 1 to 24 and compared states elicited by independently sampled contexts specifying the same task, focusing on layer~40 of Llama-3.1~70B, near the functional transition identified above (\textit{Materials and Methods}~\ref{sec:methods-representation}). As the number of demonstrations increased, both the directions of query-general mean activity and the GCCA-derived subspaces of centered query-dependent activity became more consistent across contexts and more closely aligned with the 24-demonstration reference condition (Fig.~\ref{fig:context-effect}a--b). In the reverse dictionary task, cosine similarity to the reference mean direction increased from $0.791 \pm 0.008$ to $0.988 \pm 0.001$, while subspace overlap increased from $0.579 \pm 0.006$ to $0.880 \pm 0.003$. The relational structure of projected query representations also became more consistent, with RSA based on cosine distances increasing from $0.859 \pm 0.007$ to $0.972 \pm 0.003$. Multidimensional scaling (MDS) of context-specific mean directions further illustrated this convergence. As the number of demonstrations increased, mean directions clustered more tightly and approached those of the 24-demonstration reference condition (Fig.~\ref{fig:context-effect}d).

This representational convergence was accompanied by improvements in task performance. Exact-match accuracy was strongly correlated with mean-direction similarity to the 24-demonstration reference ($\rho = 0.970$, 95\% CI: 0.947 to 0.994; Fig.~\ref{fig:context-effect}c). Positive associations were also observed for subspace overlap ($\rho = 0.946$, 95\% CI: 0.917 to 0.983) and RSA ($\rho = 0.915$, 95\% CI: 0.871 to 0.987), with consistent patterns across other tasks. Thus, as contextual evidence accumulated, the organization of the induced state became increasingly consistent and less dependent on the particular set of demonstrations, with greater representational alignment accompanying more accurate inference.

To determine whether the functional benefit of contextual evidence was embodied in the induced state itself, we transferred states at successive layers from donor contexts containing $N$ demonstrations to recipient runs with the same query but no demonstrations. We compared transfer of the full state, mean activity alone, the centered GCCA component alone, and the two components jointly. For all values of $N$, recovery was measured relative to the gain in the expected label's log probability from 0 to 24 demonstrations in unpatched runs (Fig.~\ref{fig:context-effect}e--f).

With 24-demonstration donors, full-state transfer at layer~36 recovered 97.87\% (95\% CI: 95.95\% to 99.75\%) of this gain in reverse dictionary and 99.21\% (95\% CI: 98.24\% to 100.16\%) in Country--Capital. Recovery remained near complete through the final layer. Mean activity alone conveyed much of this benefit near the functional transition, recovering 90.63\% (95\% CI: 85.96\% to 95.04\%) and 75.57\% (95\% CI: 66.43\% to 83.67\%) at layer~36 in the two tasks, respectively. As mean-only recovery declined at later layers, recovery through the centered GCCA component increased. Joint transfer recovered more than 90\% of the gain at every layer from~38 to~79 in both tasks. Thus, consistent with the depth-dependent complementarity identified above (Section~\ref{sec:results-organization}), mean activity alone conveyed most of the benefit of demonstrations near the functional transition, while its declining efficacy later in processing was complemented by structured query-dependent activity.

Substantial recovery was possible even with a single donor demonstration and generally increased with the number of donor demonstrations. At layer~40 in the reverse dictionary task, mean-only recovery increased from 77.37\% (95\% CI: 71.43\% to 83.12\%) with one donor demonstration to 84.31\% (95\% CI: 78.68\% to 89.88\%) with 24 demonstrations. Full-state recovery increased from 91.65\% (95\% CI: 87.60\% to 95.53\%) to 98.74\% (95\% CI: 97.51\% to 99.98\%) over the same comparison.

Together, these findings show that even a single demonstration can induce a functionally effective state. Accumulating contextual evidence promotes convergence in representational organization across contexts and generally enhances the functional efficacy of the induced state in supporting task-dependent predictions, even when transferred to contexts lacking demonstrations.

\subsection{The functional state configures task-dependent computation}
\label{sec:results-function}

\begin{figure}[t!]
\centering
\includegraphics[width=.85\textwidth]{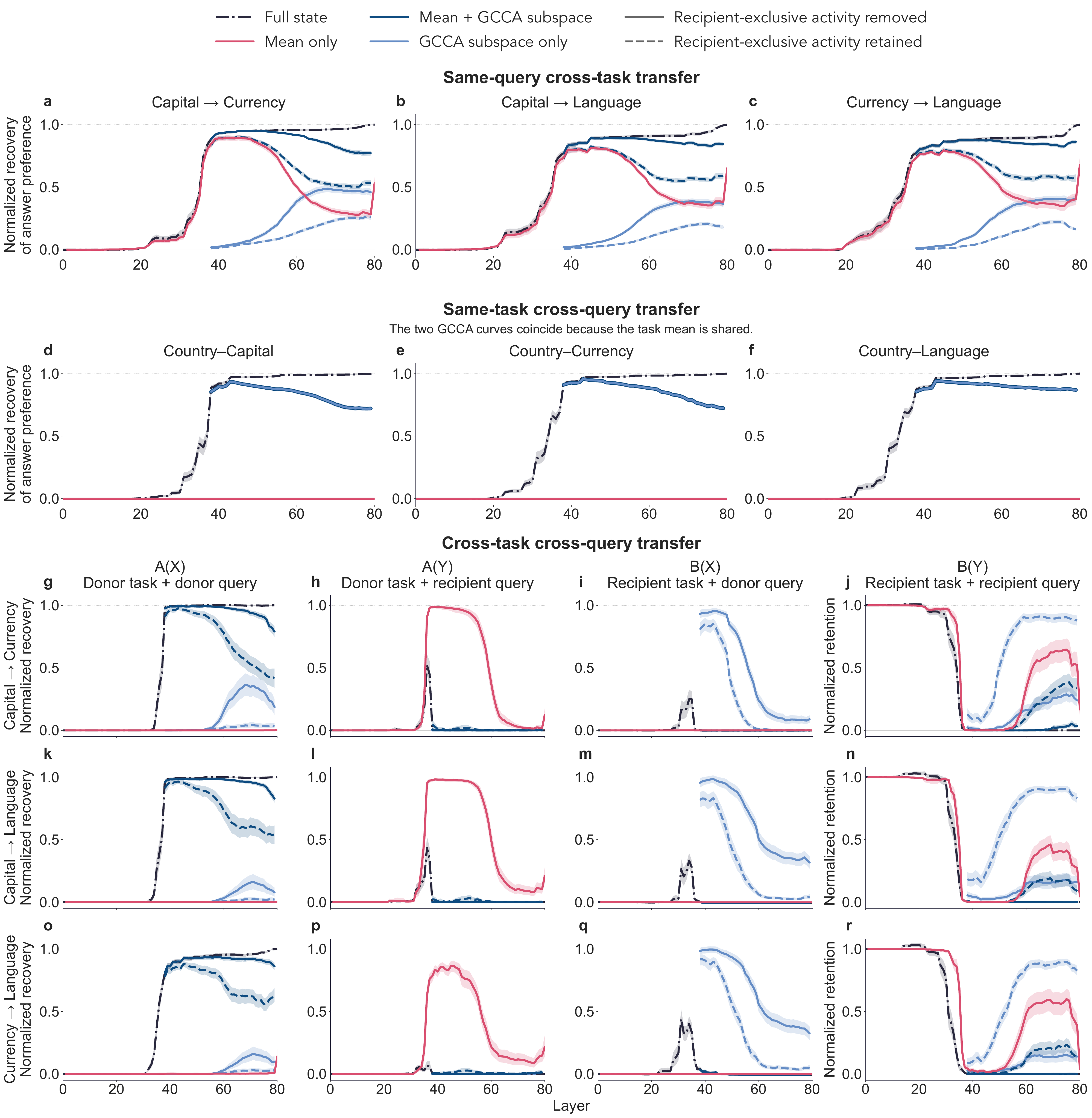}
\caption{The functional state configures task-dependent computation. Residual-stream activity or selected components were transferred from a donor run to a recipient run at the indicated layer (x-axis). 
\textbf{a--c}, Same-query cross-task transfer from donor task $A$ to recipient task $B$ for query $Y$. The y-axes show normalized recovery of donor-task preference, based on $\log p(A(Y))-\log p(B(Y))$. Panel titles indicate the direction of transfer, from donor to recipient. 
\textbf{d--f}, Same-task cross-query transfer from donor query $X$ to recipient query $Y$ under task $A$. The y-axes show normalized recovery of donor-query preference, based on $\log p(A(X))-\log p(A(Y))$. In \textbf{a--f}, scores of 0 and 1 correspond to unpatched recipient and donor preferences, respectively.
\textbf{g--r}, Cross-task cross-query transfer from donor task $A$ with query $X$ to recipient task $B$ with query $Y$. Columns show normalized recovery of $A(X)$ (\textbf{g}, \textbf{k}, \textbf{o}), $A(Y)$ (\textbf{h}, \textbf{l}, \textbf{p}), and $B(X)$ (\textbf{i}, \textbf{m}, \textbf{q}), followed by normalized retention of $B(Y)$ (\textbf{j}, \textbf{n}, \textbf{r}). Row labels indicate donor-to-recipient task directions. 
Black curves show full-state transfer; red curves show replacement of the recipient mean with the donor mean; dark- and light-blue curves show transfer of centered donor activity within the GCCA-derived subspace with and without mean replacement, respectively. For GCCA-based interventions in \textbf{a--c} and \textbf{g--r}, solid and dashed curves indicate removal or retention, respectively, of the recipient-exclusive activity within the recipient subspace (\textit{Materials and Methods}~\ref{sec:methods-cross-task-patching}). In \textbf{d--f}, the donor and recipient share the same mean, such that mean replacement leaves the prediction unchanged and the two GCCA-based transfer curves coincide. GCCA interventions are shown over the analyzed layer range. Shaded bands denote pointwise 95\% bootstrap confidence intervals from 10,000 resamples, with crossed resampling of contexts and queries.
}
\label{fig:task-config}
\end{figure}

We next asked how the functional state configures task-dependent computation and whether its query-general and query-dependent components make dissociable causal contributions. To this end, we varied the task and query, separately and jointly, between donor and recipient runs. We replaced the recipient mean with the donor mean, transferred centered donor activity within the donor-task GCCA subspace, or combined these interventions, using full-state transfer as a reference. Unless otherwise specified, cross-task subspace interventions also removed centered recipient activity along recipient-task GCCA directions orthogonalized against the donor subspace (recipient-exclusive activity; \textit{Materials and Methods}~\ref{sec:methods-cross-task-patching}).

We first held the query fixed and varied the task, measuring normalized recovery of the log-probability preference for the donor-task answer over the recipient-task answer (Fig.~\ref{fig:task-config}a--c). Across the three transfer directions shown, full-state transfer began to redirect predictions around layer~30 and recovered an average of 80.16\% (95\% CI: 78.21\% to 81.91\%) of the natural donor--recipient preference gap over layers~36--40, remaining effective through the final layer. Mean transfer followed a similar initial profile, recovering 76.04\% (95\% CI: 73.88\% to 77.99\%) over the same window, yet its efficacy declined after layers~45--50. Over layers~61--79, joint transfer recovered 84.27\% (95\% CI: 83.30\% to 85.16\%) of the preference gap, compared with 36.98\% (95\% CI: 34.59\% to 39.27\%) for mean transfer alone and 40.66\% (95\% CI: 38.67\% to 42.61\%) for the centered-subspace intervention. Thus, mean transfer alone could redirect the task applied to the query near the mid-depth transition, whereas joint transfer was substantially more effective than either component intervention alone at later processing stages.

We next held the task and demonstration context fixed and varied the query, measuring normalized recovery of the preference for the donor query's answer over the recipient query's answer (Fig.~\ref{fig:task-config}d--f). The two runs shared the same mean, so mean replacement left the recipient state unchanged by construction. Full-state transfer began to shift predictions toward the donor query's answer around layer~30. At layer~40, recovery averaged 91.71\% (95\% CI: 90.69\% to 92.60\%) across the three country-relation tasks, closely matched by 90.10\% (95\% CI: 89.01\% to 91.08\%) for centered-subspace transfer. The effects of the two interventions gradually diverged at later layers. At layer~79, full-state recovery reached 99.88\% (95\% CI: 99.85\% to 99.90\%), whereas GCCA-subspace recovery was 77.12\% (95\% CI: 76.03\% to 78.20\%). Nevertheless, centered-subspace transfer at this depth reversed answer preference in favor of the donor query's answer in 95.09\% (95\% CI: 93.19\% to 96.82\%) of trials that initially favored the recipient query's answer. Thus, structured query-dependent activity supported causal manipulation of the query expressed in the prediction under an unchanged task, nearly reproducing the full-state effect near the transition and retaining substantial efficacy at later stages of processing.

Finally, we varied both task and query to test whether task and query influences could be manipulated separately within the same recipient computation. Let $A$ and $B$ denote the donor and recipient tasks, and $X$ and $Y$ their respective queries. We assessed normalized recovery of the donor answer $A(X)$ and the recombined task--query answers $A(Y)$ and $B(X)$, alongside retention of the original recipient answer $B(Y)$ (\textit{Materials and Methods}~\ref{sec:methods-cross-task-patching}; Fig.~\ref{fig:task-config}g--r). Full-state transfer transiently promoted the recombined answers near the transition before strongly recovering $A(X)$ from approximately layer~40 onward. The transient effects are consistent with an interaction between transferred activity and contextual influences retained in the recipient computation.

The component interventions revealed a functional dissociation between the task applied and the query answered. Mean transfer selectively promoted $A(Y)$, applying the donor task to the recipient query, with recovery averaging 91.95\% (95\% CI: 90.12\% to 93.61\%) over layers~36--50 (Fig.~\ref{fig:task-config}h,l,p). Removing the recipient mean alone reduced retention of $B(Y)$ without appreciably promoting $A(Y)$, indicating that suppression of the original recipient answer was insufficient to account for task redirection. By comparison, centered-subspace intervention preferentially promoted $B(X)$, applying the recipient task to the donor query, with recovery averaging 95.21\% (95\% CI: 93.16\% to 97.19\%) over layers~40--50 and negligible recovery of $A(X)$ over the same window (Fig.~\ref{fig:task-config}i,m,q). Thus, transferring task-associated mean activity could change the task expressed in the prediction while retaining the recipient query, whereas transferring centered query-dependent activity could change the query expressed under the recipient task.

These selective effects weakened at later layers. Mean transfer became less effective at promoting $A(Y)$, while recovery of $B(X)$ under centered-subspace transfer declined and some recovery of $A(X)$ appeared. Joint transfer, by contrast, strongly recovered $A(X)$ from approximately layer~40 onward, with recovery averaging 92.64\% (95\% CI: 91.52\% to 93.66\%) over layers~61--79 (Fig.~\ref{fig:task-config}g,k,o). Retaining recipient-exclusive activity reduced joint recovery by 34.09 percentage points (95\% CI: 29.96 to 38.51) over this late-layer window; the corresponding control also weakened same-query cross-task transfer (Fig.~\ref{fig:task-config}a--c). These comparisons indicate that retained recipient-exclusive activity contributed to the persistence of recipient-consistent predictions, limiting the efficacy of donor-state transfer. 

Together, these findings reveal a depth-dependent functional dissociation within the context-induced state. Near the mid-depth transition, mean activity and structured query-dependent activity could be manipulated to selectively redirect the task applied and the query answered, respectively. These influences became less independently manipulable later in processing, even though joint transfer remained highly effective. The functional state thus provides a means by which contextual information can causally configure task-dependent computation.

\subsection{Downstream task-conditioned query processing mediates task reconfiguration}
\label{sec:results-reconfig}

\begin{figure}[t!]
\centering
\includegraphics[width=\textwidth]{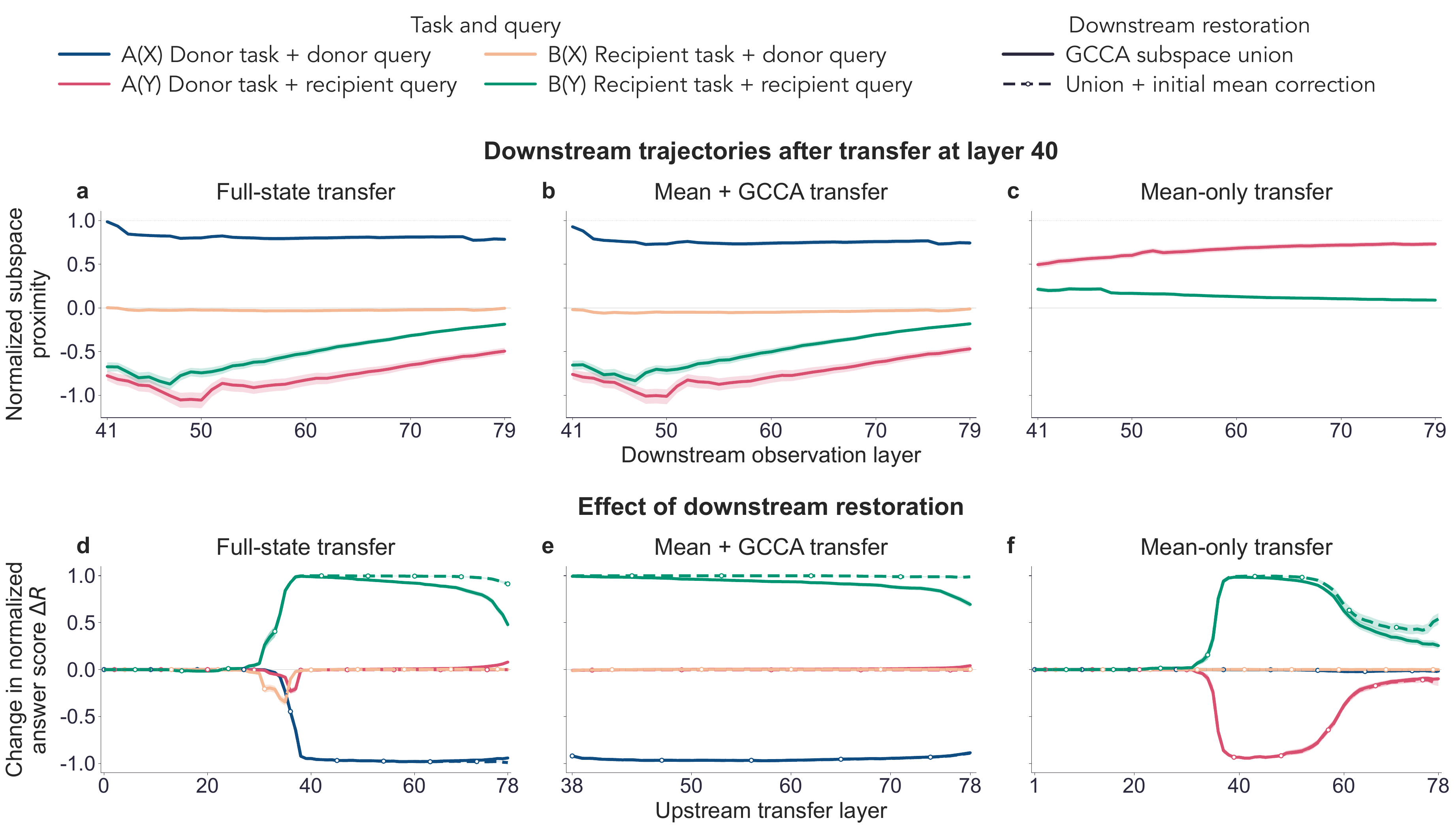}
\caption{Downstream task-conditioned query processing mediates task reconfiguration. \textbf{a--c}, Downstream representational trajectories following cross-task, cross-query transfer from Country--Capital to Country--Currency at layer~40. Columns show full-state transfer (\textbf{a}), joint transfer of the mean and centered GCCA component (\textbf{b}), and mean-only transfer (\textbf{c}). The x-axes indicate the downstream observation layer. Curves show proximity to the clean representations of different task--query combinations across subsequent layers. Proximity was computed from Euclidean distances within the GCCA subspace of the corresponding target task, normalized by the distance between clean representations of the same query under the two tasks. A value of 1 indicates coincidence with the projected target, 0 indicates a distance equal to the natural task gap, and negative values indicate greater distances. Colors identify the four combinations of donor and recipient tasks ($A$ and $B$) and queries ($X$ and $Y$).
\textbf{d--f}, Effects of downstream restoration following the corresponding transfer interventions at varying upstream layers, averaged across all six directed transfers among the capital, currency, and language tasks. The x-axes indicate the upstream transfer layer. Solid lines show restoration of clean recipient $B(Y)$ activity within the union of donor and recipient GCCA subspaces at each available downstream layer. Dashed lines additionally correct the mean displacement outside this union at the first restoration layer. The y-axes show the change in normalized answer score relative to matched transfer alone, $\Delta R_T=R_{T,\mathrm{restored}}-R_{T,\mathrm{transfer}}$ (\textit{Materials and Methods}~\ref{sec:methods-cross-task-patching}). Positive and negative values indicate increased and suppressed answer probabilities, respectively; zero indicates no additional effect of restoration.
Shading denotes pointwise 95\% confidence intervals from 10,000 crossed bootstrap resamples of the five demonstration contexts and recipient queries.
}
\label{fig:restoration}
\end{figure}

We further investigated whether the task reconfiguration induced by state transfer (Section~\ref{sec:results-function}) was mediated by downstream task-conditioned query processing. We tracked representational trajectories following cross-query cross-task transfer at layer~40, measuring proximity to clean task--query references within the GCCA subspace of each reference task (\textit{Materials and Methods}~\ref{sec:methods-cross-task-patching}). For Country--Capital to Country--Currency transfer, full-state transfer and joint transfer of the mean and centered GCCA component yielded downstream representations that maintained high proximity to the donor-task reference for the donor query, $A(X)$ (Fig.~\ref{fig:restoration}a--b). Across observation layers~41--79, normalized proximity to $A(X)$ averaged 81.45\% (95\% CI: 79.63\% to 83.22\%) after full-state transfer and 75.78\% (95\% CI: 73.84\% to 77.58\%) after joint transfer. The corresponding scores remained near zero for $B(X)$ and negative for $A(Y)$ and $B(Y)$. 

Mean-only transfer instead induced a trajectory toward the donor-task reference for the recipient query, $A(Y)$ (Fig.~\ref{fig:restoration}c). From observation layer~41 to layer~79, normalized proximity to $A(Y)$ increased from 49.57\% (95\% CI 45.91\% to 53.04\%) to 73.16\% (95\% CI 70.44\% to 75.66\%), while proximity to the original recipient reference, $B(Y)$, decreased from 21.36\% (95\% CI 18.92\% to 24.16\%) to 8.90\% (95\% CI 7.66 to 10.18\%). The downstream trajectories thus corresponded to the task--query combinations promoted by the respective interventions, with similar patterns observed across other transfer layers and tasks. Notably, $A(Y)$ corresponded to a task--query combination present in neither the donor nor the recipient run, suggesting that mean transfer reconfigured how the recipient query was subsequently processed rather than simply transferring a query representation from the donor.

To test whether the altered downstream activity contributed causally to the behavioral reconfiguration, we restored the clean recipient activity within the union of the donor- and recipient-task GCCA subspaces at each available downstream layer following the upstream intervention (\textit{Materials and Methods}~\ref{sec:methods-cross-task-patching}). Restoration effects were measured as changes in normalized answer scores relative to upstream transfer alone. Across all six directed transfers among the country-relation tasks, downstream restoration counteracted the changes in prediction induced by upstream transfer. For transfer at layer~40, restoration reduced the normalized $A(X)$ score by 0.948 (95\% CI: 0.941 to 0.954) after full-state transfer and by 0.946 (95\% CI: 0.939 to 0.953) after joint transfer. The corresponding increases in the $B(Y)$ score were 0.990 (95\% CI: 0.985 to 0.994) and 0.990 (95\% CI: 0.986 to 0.994), respectively (Fig.~\ref{fig:restoration}d--e).

Downstream restoration also reversed the behavioral effect of mean-only transfer at layer~40, reducing the normalized $A(Y)$ score by 0.934 (95\% CI: 0.920 to 0.946) and increasing the $B(Y)$ score by 0.984 (95\% CI: 0.978 to 0.989) (Fig.~\ref{fig:restoration}f). Thus, restoring downstream activity within the identified subspaces was sufficient to largely reverse the effect of an upstream mean manipulation, even without additionally correcting mean displacement outside these subspaces. For transfers at later layers, an additional correction of mean displacement orthogonal to the union at the first restoration layer further strengthened recovery of $B(Y)$. Collectively, these findings support a mechanism in which task-associated activity near the mid-depth transition configures subsequent query processing, with the resulting task-conditioned representations undergoing further transformations and mediating the reconfiguration of task-dependent predictions.

\section{Discussion}
\label{sec:discussion}

Our findings support a \textit{functional-state framework} for flexible computation in which a single context-induced internal state embodies both the configuration of computation and the information being processed under that configuration. Within this state, activity shared across queries reflects task structure inferred from contextual experience and helps configure the subsequent processing of individual queries. This account thus offers a mechanistic bridge between contextual inference and cognitive control~\citep{heald_computational_2023, miller_integrative_2001, vaidya_abstract_2022, badre_cognitive_2025}.

In the pretrained LLM we studied, this state became functionally effective at intermediate layers, supporting task-dependent predictions even when further access to the preceding context was blocked or contextual information was disrupted (Fig.~\ref{fig:transition}). Even a single demonstration could induce such a state. As contextual evidence accumulated, the organization of the state became increasingly consistent across contexts and gained in functional efficacy (Fig.~\ref{fig:context-effect}). This organization also exhibited relative stability across successive processing stages (Fig.~\ref{fig:organization}). Selective interventions revealed partially dissociable yet complementary computational roles for task-associated mean activity and structured, task-conditioned query variation (Figs.~\ref{fig:organization} and~\ref{fig:task-config}). Crucially, manipulating task-associated activity could redirect predictions for the same query according to an alternative task, an effect mediated by downstream task-conditioned query processing (Fig.~\ref{fig:restoration}).

To characterize the organization of the functional state, we decompose residual-stream activity at the final query delimiter as
\begin{equation}
    \mathbf{h}_{\ell}(T,q)
    = \boldsymbol{\mu}_{\ell}(T)
    + \mathbf{U}_{\ell}(T)\mathbf{z}_{\ell}(T,q)
    + \boldsymbol{\varepsilon}_{\ell}(T,q).
    \label{eq:organization}
\end{equation}
Here, $\mathbf{h}_{\ell}(T,q) \in \mathbb{R}^{d_{\ell}}$ denotes the internal state at layer~$\ell$ for a given task context $T$ and query $q$, and $\boldsymbol{\mu}_{\ell}(T) = \mathbb{E}_{q}[\mathbf{h}_{\ell}(T,q)]$ denotes mean activity across queries within a fixed demonstration context. The columns of $\mathbf{U}_{\ell}(T) \in \mathbb{R}^{d_{\ell} \times k_{\ell}}$ form an orthonormal basis for the task-conditioned subspace identified by GCCA (\textit{Materials and Methods}~\ref{sec:methods-representation}). The vector $\mathbf{z}_{\ell}(T,q) \in \mathbb{R}^{k_{\ell}}$ specifies the coordinates of centered query-dependent activity within this subspace, and $\boldsymbol{\varepsilon}_{\ell}(T,q)$ captures the remaining activity orthogonal to it. In this formulation, contextual experience can shape both the activity shared across queries and the representational subspace within which individual queries are encoded. Our causal interventions give this geometric distinction a functional interpretation. Task-associated activity contributes to configuring subsequent computation, whereas structured query-dependent activity carries information about individual inputs in a form shaped by the inferred task.

A central challenge in flexible cognition is to reconcile the representational demands of contextual inference and cognitive control~\citep{vaidya_abstract_2022, badre_cognitive_2025}. Contextual inference benefits from representations that capture shared structure across experiences while abstracting away from irrelevant details~\citep{niv_learning_2019, heald_computational_2023}. Using this structure to guide subsequent computation places additional demands on representational organization~\citep{miller_integrative_2001, mante_context_2013}, including sensitivity to task-relevant information, separability of representations supporting distinct computations, and sufficient stability for reliable downstream readout as neural activity evolves~\citep{kikumoto_transient_2024}. Our findings suggest how these demands may be jointly accommodated through the functional organization of a single internal state. The functional interdependence of task-associated and query-dependent activity enables abstract task structure to selectively shape how individual inputs are represented and processed (Figs.~\ref{fig:organization} and~\ref{fig:restoration}). Their partial functional separability, in turn, allows different computations to be applied to the same input and the same computation to be applied to different inputs (Fig.~\ref{fig:task-config}). Beyond the mid-depth transition, the representational subspaces capturing query-dependent variation became increasingly differentiated across tasks involving the same inputs (\textit{SI Appendix}, Fig.~\ref{fig:cross-task-overlap-gcca-si}). Such differentiation may help maintain the separability of distinct task-dependent computations, while the relative stability of representational organization across layers within a task may support reliable downstream readout as individual activity patterns evolve (Fig.~\ref{fig:organization}). Together, these properties offer a candidate mechanism through which abstract task structure inferred from contextual experience can be translated into the selective control of ongoing computation.

How can such a functional state configure computation in a network whose parameters remain fixed? Previous studies have shown how explicit task cues can configure computation in trained neural networks by shaping the geometry and dynamics of neural activity~\citep{mante_context_2013, yang_task_2019, flesch_orthogonal_2022, dubreuil_role_2022, driscoll_flexible_2024}. Our findings suggest that a comparable form of control can emerge when task demands must be inferred from contextual experience, with task-associated activity shared across queries serving as an internally generated control signal. Although task-associated and query-dependent activity combine additively in representational space (Eq.~\ref{eq:organization}), their computational effects need not be additive. In a nonlinear network, changes in task-associated activity can alter the effective transformation applied to query-dependent activity, enabling the same input to be processed differently across tasks. This account predicts that the behavioral consequences of manipulating task-associated activity should depend on corresponding changes in downstream query processing. Consistent with this prediction, transferring task-associated activity shifted downstream representations of the same query toward those associated with an alternative task (Figs.~\ref{fig:task-config} and~\ref{fig:restoration}). Restoring activity within downstream task-conditioned subspaces largely reversed the resulting changes in predictions (Fig.~\ref{fig:restoration}). Together, these findings suggest that contextual experience can dynamically reconfigure previously acquired computational capabilities by shaping the functional organization of the internal states on which subsequent network operations act (Fig.~\ref{fig:context-effect}).

An intriguing parallel with human cognitive control concerns the emergence of high-dimensional yet relatively stable representational organization as neural activity becomes functionally effective. In humans, successful context-dependent action selection is preceded by a transient expansion of representational dimensionality that coincides with the temporal stabilization of conjunctive representations encoding task rules, stimuli, and responses~\citep{kikumoto_transient_2024}. In the pretrained LLM we studied, the effective dimensionality of query-dependent activity increased markedly around the functional transition, accompanied by substantial cross-layer alignment of the subspaces carrying task-conditioned query variation (Figs.~\ref{fig:transition} and~\ref{fig:organization}). Despite fundamental differences in architecture and learning mechanisms, these parallels suggest that flexible computation across diverse neural systems may be supported by a shared organizational principle, whereby neural activity is dynamically structured to accommodate changing task demands while maintaining sufficient stability for reliable downstream computation.

The possibility of shared organizational principles makes LLMs useful experimental systems for developing mechanistic hypotheses about biological cognitive control. One unresolved question concerns how changes in the organization of task representations affect controlled behavior~\citep{badre_cognitive_2025}. In particular, as task and stimulus information become integrated during task execution~\citep{kikumoto_transient_2024}, to what extent can their respective influences on behavior be independently manipulated? Our findings suggest that representational integration can coexist with functional differentiation and that the degree of functional separability may vary across processing stages. Near the functional transition, selective manipulation of task-associated and query-dependent activity could change which task was applied to a given query or which query was processed under a given task. At later layers, these selective effects weakened, while joint transfer remained highly effective (Fig.~\ref{fig:task-config}). Together with the decreasing cross-task overlap of query-dependent subspaces (\textit{SI Appendix}, Fig.~\ref{fig:cross-task-overlap-gcca-si}), these findings raise the possibility that task and input information become increasingly integrated within task-specific representations as computation proceeds. In biological systems, selectively perturbing task-associated activity toward an alternative rule might favor the response prescribed by that rule for the current stimulus, whereas perturbing stimulus-dependent activity toward that evoked by another stimulus might favor the response to that stimulus under the prevailing rule. Critically, the behavioral effects of these perturbations may become less readily dissociable as action selection progresses, even when task-relevant representational geometry remains relatively stable. Together, these findings provide a mechanistic basis for investigating how the behavioral consequences of neural perturbations depend on both the functional organization of the targeted representations and the stage of processing.

The functional-state framework also offers a perspective on the effectiveness and limitations of transferable task representations in LLMs. Previous studies of in-context learning have shown that task information can be distilled into compact representations that steer behavior across contexts~\citep{hendel2023context, liu_icv_2024, todd2024function}, although transferring such representations alone does not always suffice for successful task execution~\citep{dong_understanding_2026, tikhonov_one_2026}. Our findings suggest that the effectiveness of a transferable task representation may depend on both the information it carries and the functional organization of the state into which it is introduced. The capacity of task-associated activity to redirect subsequent query processing helps explain why compact task representations can induce task-specific behavior across contexts (Figs.~\ref{fig:task-config} and~\ref{fig:restoration}). However, the complementary contribution of structured, task-conditioned query variation suggests why transferring task-associated activity alone may not fully restore performance (Figs.~\ref{fig:context-effect} and~\ref{fig:task-config}). Indeed, retaining query-dependent activity specific to the recipient task reduced transfer efficacy even when the same donor components were transferred (Fig.~\ref{fig:task-config}). These results highlight a distinction between transferring a representation of a task and reconfiguring the computations required to execute it. To the extent that a query representation has already become specialized for one task, switching to another may require modifying that representation as well.

Intermediate layers of LLMs are often effective sites for altering task-dependent computation, yet the functional basis of such effectiveness remains unclear. Previous studies have identified intermediate layers at which task representations exert particularly strong causal effects on predictions~\citep{hendel2023context, todd2024function, tikhonov_one_2026} or beyond which direct access to contextual demonstrations becomes largely unnecessary~\citep{sia2024where}. Representational analyses have further identified an intermediate stage characterized by the emergence of abstract representations that transfer effectively across downstream tasks~\citep{cheng_emergence_2025, skean_layer_2025}. Our findings suggest how these observations may be functionally related. Around the mid-depth transition, context-induced states became functionally effective, and their organization became increasingly consistent across contexts as contextual evidence accumulated (Figs.~\ref{fig:transition} and~\ref{fig:context-effect}). At this stage, task-conditioned subspaces carrying query-dependent variation exhibited greater overlap across related tasks than at later layers (\textit{SI Appendix}, Fig.~\ref{fig:cross-task-overlap-gcca-si}), and task-associated and query-dependent activity could be flexibly recombined to reconfigure subsequent computation (Figs.~\ref{fig:task-config} and~\ref{fig:restoration}). Intermediate layers may therefore be particularly amenable to reconfiguration because task structure abstracted from contextual experience can already guide subsequent computation, while query representations, although task-conditioned, remain sufficiently flexible to support alternative computations. This account predicts that the effectiveness of selective reconfiguration across tasks and models should track the emergence of such functional organization rather than network depth \textit{per se}.

Our findings characterize how functional states emerge during inference and configure subsequent computation in a pretrained network, while leaving open how the capacity to form such states is acquired. Identifying the circuit-level operations that give rise to this functional organization and tracing their development over the course of pretraining could help clarify the computational origins of such flexibility. Moreover, our analyses were restricted to a single pretrained LLM and to tasks specified through input--output demonstrations. Extending these analyses across architectures, training regimes, and forms of contextual experience, including instructions, feedback, and multi-turn interactions, would help distinguish general organizational principles from features specific to particular models or paradigms.

The broader question is whether the functional-state framework captures computational principles shared by biological and artificial neural systems. Qualitative parallels with human cognitive control motivate this possibility without implying mechanistic equivalence. The experimental tractability of LLMs, particularly the ability to measure and manipulate internal activity at successive stages of processing, makes them valuable computational models for developing mechanistic hypotheses about such principles. Comparative studies combining representational analyses with causal interventions could then test whether analogous forms of functional organization arise from contextual experience and configure computation in comparable ways across neural systems. Our work thus provides a mechanistic basis for investigating the computational principles that enable neural systems to adapt their behavior flexibly to changing contexts.

\section{Materials and Methods}
\label{sec:methods}

\subsection{Large language models}
\label{sec:methods-llms}

We used open-weight base models---LLMs pretrained with a next-token prediction objective without subsequent supervised instruction tuning or reinforcement learning, as access to the model weights and intermediate activations allowed for our representational and causal analyses. Our primary analyses focused on Llama-3.1~70B, a Transformer-based LLM pretrained on over 15 trillion tokens~\citep{dubey_llama_2024}, which exhibited the strongest overall performance on our in-context inference tasks among the models evaluated.

\subsection{In-context inference tasks}
\label{sec:methods-tasks}

We primarily examined two families of in-context inference tasks: (1) reverse dictionary, in which models infer concepts from natural-language descriptions and generate their corresponding labels in a specified language, such as English or French, and (2) country relations, in which models retrieve a country's capital, currency, or language according to the relation specified by context. These tasks provide complementary settings involving linguistic descriptions and factual relations, and have been used to probe conceptual representations~\citep{xu_revealing_2025} and in-context learning in LLMs~\citep{todd2024function}. Within each task family, contextual demonstrations can specify different expected outputs for the same query, providing a controlled setting for examining how LLMs adapt their behavior to varying contexts.

For the reverse dictionary task, we used the THINGS database~\citep{hebart_things_2019, hebart_things-data_2023} (available at \url{https://osf.io/jum2f/}), which contains 1,854 concrete, nameable object concepts selected to be representative of everyday objects commonly used in American English. Each concept is associated with a WordNet synset identifier and the corresponding definitional descriptions. We used these descriptions as inputs and the associated concept names as target labels. For the country relation tasks, we adopted the country names from the datasets used by \citep{todd2024function} and obtained the corresponding capital cities, currencies, and languages from GeoNames (\url{https://download.geonames.org/export/dump/}).

For each task, LLMs were presented with $N$ randomly sampled input--label pairs as demonstrations, formatted as ``[Input] $\Rightarrow$ [Label]'', followed by a query input and the delimiter ``$\Rightarrow$''. We varied the number of demonstrations ($N \in \{1,3,6,12,24\}$) and evaluated LLMs' behavioral performance on examples not included in the demonstrations, using exact-match accuracy of the generated labels. Across the LLMs we tested, exact-match accuracy generally increased with the number of demonstrations and approached a plateau at approximately 24 demonstrations (Fig.~\ref{fig:behavior-si}). We thus used $N=24$ for our primary analyses unless otherwise specified. For representational analyses, we used the entire dataset as queries to characterize the internal representations of all items. Causal analyses were conducted on a designated set of query items that did not appear among the demonstrations, with the same queries used across intervention conditions. Each experimental condition was evaluated over five independent runs, each using a separately sampled set of demonstrations.

\subsection{Context cutoff}
\label{sec:methods-context-cutoff}

We used context cutoff to test how dependence on earlier prompt tokens changed with processing depth. Let $\mathbf{h}_{\ell}$ denote the residual-stream state at the final query delimiter after the first $\ell$ of the model's $L$ layers, with $\mathbf{h}_0$ denoting its input embedding. For cutoff depth $\ell \in \{0,\ldots,L\}$, attention remained unmodified through the first $\ell$ layers and was restricted in all remaining layers. Thus, $\ell=0$ applied the cutoff throughout the network, and $\ell=L$ reproduced the unmodified prediction.

Selected attention logits were set to $-\infty$ before the softmax in every head of each affected layer. Full-context cutoff restricted the delimiter's attention to itself and the beginning-of-sequence token. Demonstration cutoff and query cutoff blocked attention from the delimiter to demonstration tokens and preceding query tokens, respectively. To prevent other query positions from continuing to access demonstrations after the cutoff, demonstration-to-query isolation blocked attention to demonstration tokens from every query position, including the delimiter. Self-attention remained available in all conditions.

For each query $q$, we evaluated the probability of the target token $y_q$ corresponding to the expected answer. Let $p_q^{\mathrm{clean}}$ and $p_{k,\ell,q}$ denote this probability under unmodified attention and cutoff condition $k$ at depth $\ell$, respectively. We normalized the resulting log-probability drop by the drop under full-context cutoff throughout the network:
\begin{equation}
    D_k(\ell) =
    \frac{\log p_q^{\mathrm{clean}} - \log p_{k,\ell,q}}
         {\log p_q^{\mathrm{clean}} - \log p_{\mathrm{full},0,q}}.
\end{equation}
For a nonzero denominator, $D_k(\ell)=0$ indicates no change from the unmodified prediction, and $D_k(\ell)=1$ indicates the same drop as full-context cutoff at depth zero. This score is not restricted to $[0,1]$.

\subsection{Causal mediation analyses}
\label{sec:methods-causal-mediation-analysis}

We used activation patching to examine the functional roles of context-induced internal states and their components in in-context inference. Specifically, we tested whether restoring activity from a clean run recovered the expected prediction in a matched corrupted run. Clean prompts contained $N$ input--label demonstrations $(x_i,y_i)$ followed by a query $x_q$ and a final delimiter. We constructed matched corrupted prompts by altering the demonstration inputs, demonstration labels, or query input in separate conditions. All runs were scored against the target token $y_q$ for the original, uncorrupted query.

Unless otherwise specified, interventions targeted the residual-stream state at the final query delimiter. Let $\mathbf{h}_{\ell,q}^{\mathrm{clean}},\mathbf{h}_{\ell,q}^{\mathrm{corr}} \in \mathbb{R}^{d}$ denote this state in the clean and corrupted runs after the first $\ell$ layers, using the depth convention defined above. Each intervention was applied at a single depth in a separate forward pass, after which computation continued normally. Full-state restoration replaced the corrupted state with its clean counterpart, $\mathbf{h}_{\ell,q}^{\mathrm{patch,full}}=\mathbf{h}_{\ell,q}^{\mathrm{clean}}$.

To distinguish the causal contributions of query-general activity and query-dependent variation, we decomposed each internal state into mean activity across queries and a centered query-dependent component. Within each task and demonstration context, clean and corrupted means were estimated separately for each evaluated query $q$ using a leave-one-out procedure over matched sets of the remaining queries $\mathcal{Q}_{-q}$:
\begin{equation}
    \boldsymbol{\mu}_{\ell,-q}^{k}
    = \frac{1}{|\mathcal{Q}_{-q}|}
      \sum_{j \in \mathcal{Q}_{-q}} \mathbf{h}_{\ell,j}^{k},
    \qquad
    \mathbf{x}_{\ell,q}^{k}
    = \mathbf{h}_{\ell,q}^{k} - \boldsymbol{\mu}_{\ell,-q}^{k},
    \qquad k \in \{\mathrm{clean},\mathrm{corr}\}.
\end{equation}
where $\mathbf{x}_{\ell,q}^{k}$ denotes the centered component. 
We then characterized query-dependent variation using subspaces estimated from centered activations through PCA or GCCA (\textit{Materials and Methods}~\ref{sec:methods-representation}). For each subspace, an orthonormal basis $\mathbf{U}_{\ell} \in \mathbb{R}^{d \times r_{\ell}}$ defined the orthogonal projector $\mathbf{P}_{\ell}=\mathbf{U}_{\ell}\mathbf{U}_{\ell}^{\top}$, which was applied to both clean and corrupted states.

We restored the mean, the centered component within the selected subspace, or both:
\begin{align}
    \mathbf{h}_{\ell,q}^{\mathrm{patch,mean}}
    &= \boldsymbol{\mu}_{\ell,-q}^{\mathrm{clean}}
       + \mathbf{x}_{\ell,q}^{\mathrm{corr}}, \\
    \mathbf{h}_{\ell,q}^{\mathrm{patch,sub}}
    &= \boldsymbol{\mu}_{\ell,-q}^{\mathrm{corr}}
       + \mathbf{P}_{\ell}\mathbf{x}_{\ell,q}^{\mathrm{clean}}
       + (\mathbf{I}-\mathbf{P}_{\ell})\mathbf{x}_{\ell,q}^{\mathrm{corr}}, \\
    \mathbf{h}_{\ell,q}^{\mathrm{patch,mean+sub}}
    &= \boldsymbol{\mu}_{\ell,-q}^{\mathrm{clean}}
       + \mathbf{P}_{\ell}\mathbf{x}_{\ell,q}^{\mathrm{clean}}
       + (\mathbf{I}-\mathbf{P}_{\ell})\mathbf{x}_{\ell,q}^{\mathrm{corr}}.
\end{align}
Mean-only restoration retained the corrupted centered state. Subspace-only restoration retained the corrupted mean and centered orthogonal complement; joint restoration additionally replaced the mean.

We quantified intervention effects using the causal indirect effect \citep[CIE;][]{todd2024function}. 
Let $p_q^{\mathrm{clean}}$, $p_q^{\mathrm{corr}}$, and $p_{\ell,q}^{\mathrm{patch}}$ denote the target-token probabilities in the clean, corrupted, and patched runs, respectively. We calculated the causal indirect effect (CIE) and normalized recovery as
\begin{align}
    \mathrm{CIE}_{\ell,q}
    &= \log p_{\ell,q}^{\mathrm{patch}} - \log p_q^{\mathrm{corr}}, \\
    \mathrm{NormCIE}_{\ell,q}
    &= \frac{\mathrm{CIE}_{\ell,q}}
             {\log p_q^{\mathrm{clean}} - \log p_q^{\mathrm{corr}}}.
\end{align}
A positive CIE indicates increased target-token log probability relative to the corrupted baseline. For a nonzero clean--corrupted gap, normalized recovery is zero when the intervention leaves the corrupted target log probability unchanged and one when it restores the clean value. Normalized recovery is not restricted to $[0,1]$.

\subsection{Representational analyses of internal states}
\label{sec:methods-representation}

We characterized internal states across layers and demonstration contexts by separating query-averaged activity from centered query-dependent variation. For each task and context $c$, let $\mathbf{h}_{\ell,q}^{c}$ denote the residual-stream state for query $q$ at layer $\ell$, extracted at the final prompt token. We defined the query-general component operationally as the mean across queries, $\boldsymbol{\mu}_{\ell}^{c}$, and the centered state as $\mathbf{x}_{\ell,q}^{c} = \mathbf{h}_{\ell,q}^{c} - \boldsymbol{\mu}_{\ell}^{c}$. These centered states formed the rows of $\mathbf{X}_{\ell}^{c} \in \mathbb{R}^{n\times d}$, with corresponding rows representing the same $n$ query items across layers and contexts. We compared mean directions using cosine similarity across layers within a context or across contexts at the same layer.

We used the participation ratio (PR) to characterize the dimensionality of query-dependent variation, which is calculated as
\begin{equation}
    \operatorname{PR}_{\ell}^{c} = \frac{\left(\sum_i \nu_{\ell,i}^{c}\right)^2}{\sum_i \left(\nu_{\ell,i}^{c}\right)^2},
\label{eq:participation-ratio}
\end{equation}
where $\nu_{\ell,i}^{c}$ are the eigenvalues of the centered covariance matrix. Participation ratio was calculated from the full spectrum before dimensionality reduction. 

To identify the dominant subspaces of query-dependent variation, we applied principal component analysis (PCA) separately to each centered state matrix and retained the smallest number of components accounting for at least 95\% of its variance, yielding an orthonormal basis $\mathbf{V}_{\ell}^{c}$. We compared representations across layers and contexts using two complementary measures: subspace overlap and representational similarity analysis (RSA)~\citep{kriegeskorte_representational_2008}. Subspace overlap quantifies the extent to which two subspaces span common directions in representation space, reflecting both their relative orientations and dimensionalities. We measured it using cosine similarity between orthogonal projectors. For two subspaces with orthonormal bases $\mathbf{U}_{1}\in\mathbb{R}^{d\times k_1}$ and $\mathbf{U}_{2}\in\mathbb{R}^{d\times k_2}$, we calculated
\begin{equation}
    S_{\mathrm{proj}}(\mathbf{U}_{1},\mathbf{U}_{2})
    =
    \frac{\|\mathbf{U}_{1}^{\top}\mathbf{U}_{2}\|_{F}^{2}}
         {\sqrt{k_1k_2}}.
\label{eq:subspace-overlap}
\end{equation}
This measure is invariant to the choice of orthonormal basis within each subspace and equals the mean squared cosine of the principal angles when their dimensionalities are equal. RSA, in contrast, assessed the alignment of relational structures among query items by correlating pairwise dissimilarity matrices constructed from their orthogonally projected representations.

To identify query-dependent structure shared across layers, we fitted generalized canonical correlation analysis (GCCA)~\citep{horst_generalized_1961, kettenring_canonical_1971} separately for each demonstration context, treating the layers in a selected set $\mathcal{L}$ as different views of the same queries. The layer sets were selected based on the onset region identified through layer-wise PCA and causal patching analyses. Omitting the context superscript for clarity, we solved
\begin{equation}
    \min_{\mathbf{G},\{\mathbf{W}_{\ell}\}}
    \sum_{\ell\in\mathcal{L}}
    \left[
        \|\mathbf{G}-\mathbf{X}_{\ell}\mathbf{W}_{\ell}\|_{F}^{2}
        +\lambda\|\mathbf{W}_{\ell}\|_{F}^{2}
    \right],
    \qquad
    \text{s.t. }\mathbf{G}^{\top}\mathbf{G}=\mathbf{I}_{r},
\label{eq:gcca}
\end{equation}
where $\mathbf{G}\in\mathbb{R}^{n\times r}$ is a common latent representation of the queries, $\mathbf{W}_{\ell}\in\mathbb{R}^{d\times r}$ are layer-specific linear mappings, and $\lambda$ is a ridge-regularization parameter shared across layers. Within each analysis condition, we estimated candidate ranks separately in five demonstration contexts using permutation-null eigenvalue thresholds and used their median as the common rank for the context-specific fits.

For each layer and context, we obtained an orthonormal basis $\mathbf{U}_{\ell}^{c}$ for the column space of $\mathbf{W}_{\ell}^{c}$. We compared the resulting GCCA-derived representations across layers within each context and across independently fitted contexts at the same layer. As with the PCA-derived subspaces, we used subspace overlap to assess shared directions and RSA to assess the relational structure of projected query representations. Cross-context comparisons of mean directions and subspaces focused primarily on layers near the onset of functional effectiveness. 

To visualize cross-context variation in mean directions, we jointly embedded the context-specific means across demonstration counts using two-dimensional metric multidimensional scaling (MDS). Within each task and selected layer, pairwise dissimilarities were defined by cosine-derived chord distances,
\begin{equation}
    d_{\ell}(c,c')
    =
    \sqrt{2\left[
        1-\cos\!\left(
            \boldsymbol{\mu}_{\ell}^{c},
            \boldsymbol{\mu}_{\ell}^{c'}
        \right)
    \right]},
\end{equation}
equivalent to Euclidean distances between unit-normalized mean vectors. 

\subsection{Cross-task activation patching}
\label{sec:methods-cross-task-patching}

We used cross-task activation patching to examine how query-averaged mean activity and activity within GCCA-derived subspaces contribute to task-dependent computation. We constructed five independently sampled demonstration contexts per task, each containing $N = 24$ demonstrations, and conducted transfer analyses using a 60-item country cohort. Activations were transferred from a donor context specifying task $A$ to a recipient context specifying task $B$. In the same-query condition, both contexts contained query $Y$; in the cross-query condition, the donor contained a different query $X$, assigned through a fixed one-to-one pairing shared across contexts. Interventions were applied to the residual stream at the final prompt token, after which computation continued in the recipient run. 

\paragraph{Transfer interventions.}

For a fixed donor--recipient context pair, let $\mathbf{h}_{\ell,q}^{t}\in\mathbb{R}^{d}$ denote the residual-stream activation for query $q$ under task $t\in\{A,B\}$ at intervention site $\ell$, and let $\boldsymbol{\mu}_{\ell}^{t}$ denote the corresponding mean across queries. All means used for transfer were estimated by leave-one-out averaging, excluding the query in the corresponding run: donor query $X$ for task $A$ and recipient query $Y$ for task $B$. Let $\mathbf{U}_{\ell}^{t}$ be an orthonormal basis for the context-specific GCCA subspace. We defined the centered states and orthogonal projectors as
\begin{equation}
\label{eq:ct-states}
\begin{aligned}
\mathbf{x}_{\ell,X}^{A} &= \mathbf{h}_{\ell,X}^{A}-\boldsymbol{\mu}_{\ell}^{A},\\
\mathbf{x}_{\ell,Y}^{B} &= \mathbf{h}_{\ell,Y}^{B}-\boldsymbol{\mu}_{\ell}^{B},\\
\mathbf{P}_{\ell}^{t} &= \mathbf{U}_{\ell}^{t}(\mathbf{U}_{\ell}^{t})^{\top}.
\end{aligned}
\end{equation}
Context indices and query-exclusion indices are suppressed for clarity.

Centered-subspace transfer replaced activity within the donor-task GCCA subspace with the donor's centered activity and removed centered recipient activity along residualized recipient directions. To obtain these directions, we projected the recipient basis orthogonally to the donor subspace and orthonormalized the remaining basis:
\begin{equation}
\label{eq:ct-residualized}
\begin{aligned}
\mathbf{U}_{\ell}^{E} &= \operatorname{orth}_{\tau}\!\left[(\mathbf{I}-\mathbf{P}_{\ell}^{A})\mathbf{U}_{\ell}^{B}\right],\\
\mathbf{P}_{\ell}^{E} &= \mathbf{U}_{\ell}^{E}(\mathbf{U}_{\ell}^{E})^{\top}.
\end{aligned}
\end{equation}
Here, $\operatorname{orth}_{\tau}$ retains singular directions above a numerical threshold specified in the \textit{SI Appendix}. The centered state used for transfer was
\begin{equation}
\label{eq:ct-centered-transfer}
\widetilde{\mathbf{x}}_{\ell;X,Y} = \mathbf{P}_{\ell}^{A}\mathbf{x}_{\ell,X}^{A} + \left(\mathbf{I}-\mathbf{P}_{\ell}^{A}-\mathbf{P}_{\ell}^{E}\right) \mathbf{x}_{\ell,Y}^{B},
\end{equation}
with $X=Y$ in the same-query condition.

We compared four interventions:
\begin{equation}
\label{eq:ct-interventions}
\begin{aligned}
\mathbf{h}_{\ell,Y}^{\mathrm{mean}} &= \boldsymbol{\mu}_{\ell}^{A} + \mathbf{x}_{\ell,Y}^{B},\\
\mathbf{h}_{\ell,Y}^{\mathrm{subspace}} &= \boldsymbol{\mu}_{\ell}^{B} + \widetilde{\mathbf{x}}_{\ell;X,Y},\\
\mathbf{h}_{\ell,Y}^{\mathrm{mean+subspace}} &= \boldsymbol{\mu}_{\ell}^{A} + \widetilde{\mathbf{x}}_{\ell;X,Y},\\
\mathbf{h}_{\ell,Y}^{\mathrm{full}} &= \mathbf{h}_{\ell,X}^{A}.
\end{aligned}
\end{equation}
Mean-only transfer replaced the estimated mean while retaining the recipient's centered activation. Centered-subspace transfer retained the recipient mean, whereas the combined intervention replaced both components. Full-state transfer replaced the complete residual-stream activation at the intervention site. Additional controls retained activity along the residualized recipient directions or removed the recipient mean without adding the donor mean; their operators are given in the \textit{SI Appendix}.

\paragraph{Behavioral evaluation.}

Behavioral measures were based on the next-token probabilities of candidate labels. Let $p_s(v)$ denote this probability for candidate $v$ under condition $s$. In the same-query condition, task preference was defined as
\begin{equation}
\label{eq:ct-preference}
D_s = \log p_s\bigl(A(Y)\bigr) - \log p_s\bigl(B(Y)\bigr).
\end{equation}
Normalized recovery of donor-task preference was
\begin{equation}
\label{eq:ct-same-recovery}
R_{\mathrm{same}} = \frac{D_{\mathrm{patched}}-D_{B,Y}}{D_{A,Y}-D_{B,Y}},
\end{equation}
where the donor and recipient reference preferences were obtained from unpatched task $A$ and task $B$ runs with query $Y$, respectively. Recovery was calculated separately for each query, averaged within contexts, and then averaged equally across the available contexts.

In the cross-query condition, we evaluated $A(Y)$, $B(X)$, and $A(X)$, corresponding to the donor task applied to the recipient query, the recipient task applied to the donor query, and the complete donor task--query combination, respectively. Recovery of candidate $v$ was defined as
\begin{equation}
\label{eq:ct-cross-recovery}
R_{\mathrm{cross}}(v) = \frac{\left\langle p_{\mathrm{patched}}(v)-p_{B,Y}(v)\right\rangle
}{\left\langle p_{\mathrm{ref}(v)}(v)-p_{B,Y}(v)\right\rangle}.
\end{equation}
The natural reference conditions for $A(Y)$, $B(X)$, and $A(X)$ were $(A,Y)$, $(B,X)$, and $(A,X)$, respectively. Angle brackets denote averaging over eligible recipient queries within contexts and then equally across the available contexts.

Retention of the original recipient answer was measured separately:
\begin{equation}
\label{eq:ct-retention}
T_{B(Y)} = \frac{\left\langle p_{\mathrm{patched}}\bigl(B(Y)\bigr)\right\rangle}{\left\langle p_{B,Y}\bigl(B(Y)\bigr)\right\rangle}.
\end{equation}
A retention score of one indicates unchanged mean recipient-answer probability, and zero indicates complete suppression. 
Pointwise 95\% percentile confidence intervals were calculated using 10,000 bootstrap resamples of contexts.

\paragraph{Downstream representational changes.}
At downstream layers, we compared intervened activations with natural task--query reference states within the corresponding GCCA-derived subspace. Comparisons with $A(X)$ and $A(Y)$ used the donor-task subspace, whereas comparisons with $B(X)$ and $B(Y)$ used the recipient-task subspace. All states within a comparison were projected using the same basis and fitting mean, and their separation was measured primarily by Euclidean distance. These distances captured projected differences in both mean activity and query-dependent activity. 

\paragraph{Downstream restoration.}
Finally, we tested whether transfer-induced behavioral effects depended on subsequent departures from the natural recipient state within the union of the donor- and recipient-task GCCA subspaces. Following an upstream intervention, we restored the natural recipient's projected activation at each scheduled downstream site $k$:
\begin{equation}
\label{eq:ct-restoration}
\mathbf{h}_{k,Y}^{C}
=
\mathbf{h}_{k,Y}^{I}
+
\mathbf{P}_{k}^{\cup}
\left(\mathbf{h}_{k,Y}^{B}-\mathbf{h}_{k,Y}^{I}\right).
\end{equation}
Here, $\mathbf{P}_{k}^{\cup}$ projects onto the union of the task-specific subspaces, and $\mathbf{h}_{k,Y}^{I}$ denotes the current intervened state, including the effects of any preceding restorations. This intervention restored raw projected activity, including its mean component. In a second condition, we additionally corrected the mean at the first restoration site to match the calibration population's full mean to its natural recipient counterpart; subsequent sites used the same projected-state restoration. We evaluated the effects by comparing behavioral scores with those obtained after upstream transfer alone.

\bigskip

\backmatter



\bibliography{sn-bibliography}

\newpage

\begin{appendices}
\appendixsectionformat   
\appendixsubsectionformat
\appendixfigureformat    
\appendixtableformat
\appendixequationformat

\section{Supplementary Materials and Methods}

\subsection{GCCA dimensionality selection}
\label{si:methods-gcca-dim}

Within each analysis condition, we estimated a candidate GCCA rank separately for each of five independently sampled demonstration contexts. For each context, we generated 200 null datasets by independently permuting query correspondence across layers and recomputed the GCCA eigenvalue spectrum. At each eigenvalue position, the observed eigenvalue was compared with the 95th percentile of the corresponding null distribution. The candidate rank was the number of observed eigenvalues exceeding their position-specific thresholds. We then used the median of the five candidate ranks as a common retained dimensionality and fitted GCCA separately for each context at that rank. These position-specific thresholds were used for dimensionality selection and were not adjusted to provide familywise error control across the spectrum.

\subsection{Representational similarity analysis}
\label{si:methods-rsa}

We compared the relational structure of query representations across layers and demonstration contexts using representational similarity analysis (RSA)~\citep{kriegeskorte_representational_2008}. For PCA-derived subspaces, the query coordinates were $\mathbf{X}_{\ell}^{c}\mathbf{V}_{\ell}^{c}$, where $\mathbf{V}_{\ell}^{c}$ contains the retained orthonormal principal directions. For GCCA-derived subspaces, the query coordinates were
\begin{equation}
    \widetilde{\mathbf{Y}}_{\ell}^{c}
    =
    \mathbf{X}_{\ell}^{c}\mathbf{U}_{\ell}^{c},
\end{equation}
where $\mathbf{U}_{\ell}^{c}$ is an orthonormal basis for the column space of the fitted mapping $\mathbf{W}_{\ell}^{c}$. Thus, the GCCA RSA characterized activity projected orthogonally into the retained residual-stream subspace.

For either representation, let $\mathbf{z}_i$ denote the coordinate vector for query $i$. We constructed a representational dissimilarity matrix with entries
\begin{equation}
    D_{ij}
    =
    1-
    \frac{\mathbf{z}_i^{\top}\mathbf{z}_j}
         {\|\mathbf{z}_i\|_2\|\mathbf{z}_j\|_2}.
\end{equation}
Similarity between two representations was quantified as the Spearman correlation between corresponding upper-triangular entries of their dissimilarity matrices, excluding the diagonal. Query identities and ordering were matched across the representations being compared. For GCCA-derived subspaces, these cosine distances are identical to those between the corresponding projected residual states $\mathbf{X}_{\ell}^{c}\mathbf{U}_{\ell}^{c}(\mathbf{U}_{\ell}^{c})^\top$ and are invariant to the choice of orthonormal basis within the retained subspace.

\subsection{Cross-layer alignment of GCCA coordinates}
\label{si:methods-gcca-sim}

We separately evaluated alignment between the fitted GCCA coordinates
\begin{equation}
    \mathbf{Y}_{\ell}^{c}
    =
    \mathbf{X}_{\ell}^{c}\mathbf{W}_{\ell}^{c}.
\end{equation}
For layers $\ell$ and $\ell'$ within the same context-specific GCCA fit, alignment was measured as
\begin{equation}
    A_{\ell,\ell'}^{c}
    =
    \frac{1}{r}
    \sum_{a=1}^{r}
    \operatorname{corr}_{q}
    \left(
        Y_{\ell,qa}^{c},
        Y_{\ell',qa}^{c}
    \right),
\end{equation}
where $\operatorname{corr}_{q}$ denotes Pearson correlation across query items. This analysis compares corresponding dimensions within a common fitted coordinate system. It is reported separately from RSA of the orthogonally projected states.

\subsection{Aggregation of representational summaries}
\label{si:methods-representation-stats}

The representational summaries in Fig.~2 assigned equal weight to the five demonstration contexts. Heatmap entries show the arithmetic mean of the corresponding context-specific values. Participation-ratio curves show means across contexts, with pointwise 95\% bootstrap confidence intervals obtained from 10,000 resamples of the five context trajectories. Each resample selected complete trajectories with replacement, preserving the correspondence between layers within a context.

\subsection{Multidimensional scaling of mean directions}
\label{si:methods-mds}

For each visualization, the context-specific mean vectors at the selected task and layer were converted to unit directions. Pairwise cosine similarities were transformed into chord distances,
\begin{equation}
    d_{ij}
    =
    \sqrt{2\left[1-\cos(\boldsymbol{\mu}_i,\boldsymbol{\mu}_j)\right]},
\end{equation}
which equal the Euclidean distances between the unit-normalized mean vectors. All contexts across the displayed demonstration counts were embedded jointly in two dimensions using metric MDS.

We used the SMACOF implementation in scikit-learn version 1.7.2 with precomputed dissimilarities, eight random initializations, a maximum of 1,000 iterations per initialization, convergence tolerance $10^{-9}$, and random seed 1729. The solution with the lowest raw stress was retained. For embedded coordinates $\mathbf{b}_i\in\mathbb{R}^{2}$, raw stress was defined as
\begin{equation}
    S_{\mathrm{MDS}}
    =
    \sum_{i<j}
    \left(
        d_{ij}-\|\mathbf{b}_i-\mathbf{b}_j\|_2
    \right)^2.
\end{equation}
We additionally quantified normalized distance-reconstruction error as
\begin{equation}
    E_{\mathrm{MDS}}
    =
    \sqrt{
        \frac{S_{\mathrm{MDS}}}
             {\sum_{i<j}d_{ij}^{2}}
    }.
\end{equation}
For the embedding shown in Fig.~\ref{fig:context-effect}d, raw stress was 0.9593 and normalized distance-reconstruction error was 0.1430. 


\subsection{Additional details of cross-task activation patching}
\label{sec:si-cross-task-patching}

\paragraph{Query pairing and mean estimation.}


For cross-query transfer, we assigned donor queries to recipient queries using a deterministic derangement with random seed 42. Each recipient query $Y$ received one distinct donor query $X$, and each donor query occurred once. Within a task direction,
the same mapping was used across demonstration contexts. Pairings excluded within-task answer-label collisions; additional eligibility criteria for first-token scores are described below.

All transfer conditions, including mean-only transfer, combined transfer, and controls, used leave-one-out means that excluded the query in the corresponding run. The donor mean excluded $X$, whereas the recipient mean excluded $Y$. Thus, when $X\ne Y$, the remaining query sets differed. This policy also applied to upstream interventions in the downstream-restoration analyses. 


\paragraph{Residualized recipient directions and control interventions.}

We constructed the residualized recipient basis by singular value decomposition:
\begin{equation}
\begin{aligned}
\mathbf{M}_{\ell}
&=
(\mathbf{I}-\mathbf{P}_{\ell}^{A})
\mathbf{U}_{\ell}^{B}
=
\mathbf{V}_{\ell}
\boldsymbol{\Sigma}_{\ell}
\mathbf{R}_{\ell}^{\top},
\\
\mathbf{U}_{\ell}^{E}
&=
\bigl[
\mathbf{v}_{\ell,j}:
\sigma_{\ell,j}>10^{-4}
\bigr],
\qquad
\mathbf{P}_{\ell}^{E}
=
\mathbf{U}_{\ell}^{E}
(\mathbf{U}_{\ell}^{E})^{\top}.
\end{aligned}
\label{eq:si-ct-residualized-svd}
\end{equation}
Here, $\mathbf{v}_{\ell,j}$ denotes a left singular vector and
$\sigma_{\ell,j}$ its singular value. These retained directions
were orthogonal to the donor subspace up to numerical precision.
Erasure removed their contribution to the recipient's centered
activation. The numerical threshold was applied to the residualized
basis; it was not a variance-explained threshold. If every nonzero
residualized direction were retained,
$\mathbf{P}_{\ell}^{A}+\mathbf{P}_{\ell}^{E}$ would project onto the
full union of the donor and recipient subspaces. The thresholded
construction specified the treatment of nearly collinear directions.

For controls retaining residualized recipient activity, we used
\begin{equation}
\widetilde{\mathbf{x}}_{\ell;X,Y}^{\mathrm{retain}}
=
\mathbf{P}_{\ell}^{A}\mathbf{x}_{\ell,X}^{A}
+
(\mathbf{I}-\mathbf{P}_{\ell}^{A})
\mathbf{x}_{\ell,Y}^{B}
\label{eq:si-ct-retained-transfer}
\end{equation}
in the centered-subspace and combined interventions. We also removed
the recipient mean without adding the donor mean, either alone or
together with centered-subspace transfer:
\begin{equation}
\begin{aligned}
\mathbf{h}_{\ell,Y}^{\mathrm{mean\ removal}}
&=
\mathbf{x}_{\ell,Y}^{B},
\\
\mathbf{h}_{\ell,Y}^{\mathrm{mean\ removal+subspace}}
&=
\widetilde{\mathbf{x}}_{\ell;X,Y}.
\end{aligned}
\label{eq:si-ct-mean-removal}
\end{equation}
The latter used the residualized-direction erasure defined in the
main Methods. All operators were applied at a single upstream site,
with $X=Y$ in the same-query condition.

\paragraph{Behavioral scoring and eligible queries.}

We scored the next-token probability of each candidate label's first token. Same-query comparisons required distinct first-token IDs for $A(Y)$ and $B(Y)$ and valid relevant scores. The task-preference normalization denominator was required to be finite and to satisfy
\begin{equation}
\bigl|D_{A,Y}-D_{B,Y}\bigr|>10^{-8}.
\label{eq:si-ct-same-filter}
\end{equation}
Eligibility did not require this denominator to be positive. A recovery score of zero indicated unchanged task preference, and
one indicated the natural donor preference. Preference could shift
through increased donor-answer probability, decreased
recipient-answer probability, or both.

Cross-query comparisons required four distinct first-token IDs for
$A(Y)$, $B(X)$, $A(X)$, and $B(Y)$, together with valid relevant
scores. Recovery for each alternative candidate $v$ additionally
required
\begin{equation}
p_{\mathrm{ref}(v)}(v)-p_{B,Y}(v)>0.01.
\label{eq:si-ct-cross-filter}
\end{equation}
This condition was applied to each query pair before aggregation.
The reference conditions were $(A,Y)$ for $A(Y)$, $(B,X)$ for $B(X)$,
and $(A,X)$ for $A(X)$. Recipient retention used the identifiable-token
cohort and finite scores without an alternative-candidate gap filter.
Consequently, different outcomes could be evaluated on different query
subsets. Same-query recovery quantified changes in the log-probability
difference between task answers, whereas cross-query recovery
quantified probability differences. Neither recovery score was
restricted to $[0,1]$. Recipient retention used the ratio of mean
recipient-answer probabilities; values above one indicated enhancement.

\paragraph{Aggregation and uncertainty.}

For same-query transfer, we normalized each query separately, averaged
the resulting scores within each context, and averaged the context
means equally. Writing $\mathcal{C}$ for the available contexts and
$\mathcal{V}_{c}$ for the eligible queries in context $c$, the reported
estimate was
\begin{equation}
\overline{R}_{\mathrm{same}}
=
\frac{1}{|\mathcal{C}|}
\sum_{c\in\mathcal{C}}
\frac{1}{|\mathcal{V}_{c}|}
\sum_{Y\in\mathcal{V}_{c}}
R_{\mathrm{same},c,Y}.
\label{eq:si-ct-same-aggregation}
\end{equation}
For cross-query recovery and retention, we averaged numerator and
denominator contributions separately within contexts and then equally
across contexts before taking their ratio. Each recipient contributed
one donor assignment. Outcome-specific query masks were applied
identically to the numerator and denominator of the corresponding
score. Equal context weighting was retained when these masks produced
different numbers of eligible queries, so contexts with larger valid
cohorts did not receive greater weight.

We estimated pointwise 95\% percentile confidence intervals using
10,000 bootstrap resamples of contexts. Same-query resampling operated
on the already normalized context means. For cross-query recovery and
retention, numerator and denominator context summaries were resampled
jointly, and the ratio was recomputed in each resample. Queries were
not separately resampled. The cross-query full-state transfer curve
from the country-to-capital task to the country-to-currency task
included only one context at sites 36--79; all other plotted points
included five contexts. Between-context uncertainty was not estimable
for this single-context segment.

\paragraph{Downstream representational comparisons.}

At each downstream site $k$, we projected states using a fixed
task-specific GCCA basis and its saved fitting mean:
\begin{equation}
\begin{aligned}
\mathbf{c}_{k,s}^{\,t}
&=
(\mathbf{U}_{k}^{t})^{\top}
\bigl(
\mathbf{h}_{k,s}
-
\boldsymbol{\mu}_{k,\mathrm{fit}}^{t}
\bigr),
\\
d_k^t(s,s')
&=
\bigl\|
\mathbf{c}_{k,s}^{\,t}
-
\mathbf{c}_{k,s'}^{\,t}
\bigr\|_2.
\end{aligned}
\label{eq:si-ct-trajectory-distance}
\end{equation}
Comparisons with $A(X)$ and $A(Y)$ used $t=A$, whereas comparisons
with $B(X)$ and $B(Y)$ used $t=B$. Every state within a comparison
used the same basis and fitting mean. This fitting mean was distinct
from the leave-one-out means used to construct transfer interventions.
The common mean canceled from Euclidean differences, so these
distances retained projected differences in both mean activity and
query-dependent activity.

The cross-query geometric recovery toward $A(Y)$ used the natural
$B(Y)$-to-$A(Y)$ distance as its reference scale. Comparisons with
$A(X)$ and $B(X)$ used the natural $A(X)$-to-$B(X)$ distance,
evaluated in the corresponding task-specific subspace. We termed
these latter comparisons matched-task proximity because their
reference scale was the task difference at the donor query $X$.


\paragraph{Downstream restoration and calibration.}

We formed an orthonormal basis for the union of the two task-specific
subspaces,
\begin{equation}
\mathbf{U}_{k}^{\cup}
=
\operatorname{orth}
\!\bigl(
[\mathbf{U}_{k}^{A},\mathbf{U}_{k}^{B}]
\bigr),
\qquad
\mathbf{P}_{k}^{\cup}
=
\mathbf{U}_{k}^{\cup}
(\mathbf{U}_{k}^{\cup})^{\top}.
\label{eq:si-ct-union}
\end{equation}
At each scheduled site, projected-state restoration replaced raw
activity within this union with the matched natural recipient
activity:
\begin{equation}
\mathbf{h}_{k,Y}^{C}
=
\mathbf{h}_{k,Y}^{I}
+
\mathbf{P}_{k}^{\cup}
\bigl(
\mathbf{h}_{k,Y}^{B}
-
\mathbf{h}_{k,Y}^{I}
\bigr).
\label{eq:si-ct-projected-restoration}
\end{equation}
The current state $\mathbf{h}_{k,Y}^{I}$ included effects of preceding
restorations. This operator restored the projected mean as well as
centered activity within the union.

For the additional first-site mean correction, we estimated the
upstream-only mean displacement at the first restoration site $r$:
\begin{equation}
\boldsymbol{\delta}_{r}
=
\frac{1}{n_{\mathrm{cal}}}
\sum_{i=1}^{n_{\mathrm{cal}}}
\bigl(
\mathbf{h}_{r,i}^{\mathrm{upstream\ only}}
-
\mathbf{h}_{r,i}^{B}
\bigr).
\label{eq:si-ct-calibration-displacement}
\end{equation}
Calibration used all available recipients in a frozen population with
equal weights and fixed query assignments. It was specific to the
upstream intervention, source site, context pair, task direction, and
pairing seed, and preserved the evaluation assignments. Calibration
activations were obtained before any downstream restoration.

At $r$, the second condition applied
\begin{equation}
\mathbf{h}_{r,Y}^{MC}
=
\mathbf{h}_{r,Y}^{I}
+
\mathbf{P}_{r}^{\cup}
\bigl(
\mathbf{h}_{r,Y}^{B}
-
\mathbf{h}_{r,Y}^{I}
\bigr)
-
(\mathbf{I}-\mathbf{P}_{r}^{\cup})
\boldsymbol{\delta}_{r}.
\label{eq:si-ct-first-site-mean}
\end{equation}
The additional term corrected the mean displacement outside the
union, matching the full calibration-population mean to its natural
recipient counterpart at the first site, up to numerical precision.
Subsequent sites used projected-state restoration without an
additional full-mean correction. We compared behavioral scores with
those from the matching upstream intervention alone. These comparisons
tested dependence on departures in raw projected activity, including
its mean component.

\paragraph{Restoration schedules and intervention-site indexing.}

For each tested upstream site $\ell$, we restored activity at every
jointly available GCCA site strictly downstream of $\ell$, through
the final available site. With joint support at sites 38--79, the
schedule was
\begin{equation}
\mathcal{S}_{\ell}
=
\{\max(38,\ell+1),\ldots,79\},
\label{eq:si-ct-restoration-schedule}
\end{equation}
whenever this set was nonempty. Eligible upstream sites were
restricted to recorded activations; mean-only interventions excluded
site 0, and combined interventions required GCCA support at the
upstream site.

All interventions acted at the final prompt token. For the 80-block
primary model, indices $\ell<80$ denoted the residual entering
Transformer block $\ell$ under zero-based block indexing, and index
80 denoted the final block output. Equivalently, the site index counted
completed blocks: site 0 preceded the first block and site 80 followed
the last. These indices were used for the schedules above.

\section{Supplementary Figures and Tables}

\begin{figure}[htp]
\centering
\includegraphics[width=0.7\textwidth]{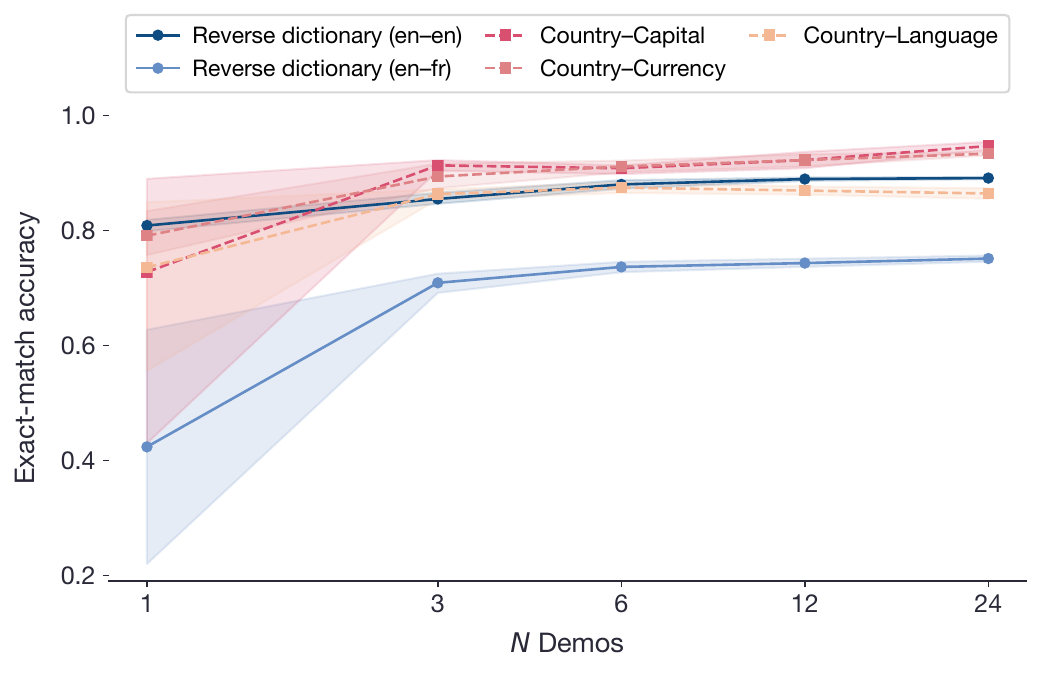}
\caption{Performance of Llama-3.1~70B on the in-context inference tasks, measured through exact match accuracy. The model was presented with $N$ demonstrations and evaluated on an independent test set. Shaded areas denote 95\% confidence intervals, calculated from 10,000 resamples across five independent runs.}\label{fig:behavior-si}
\end{figure}

\clearpage

\begin{figure}[htp]
\centering
\includegraphics[width=\textwidth]{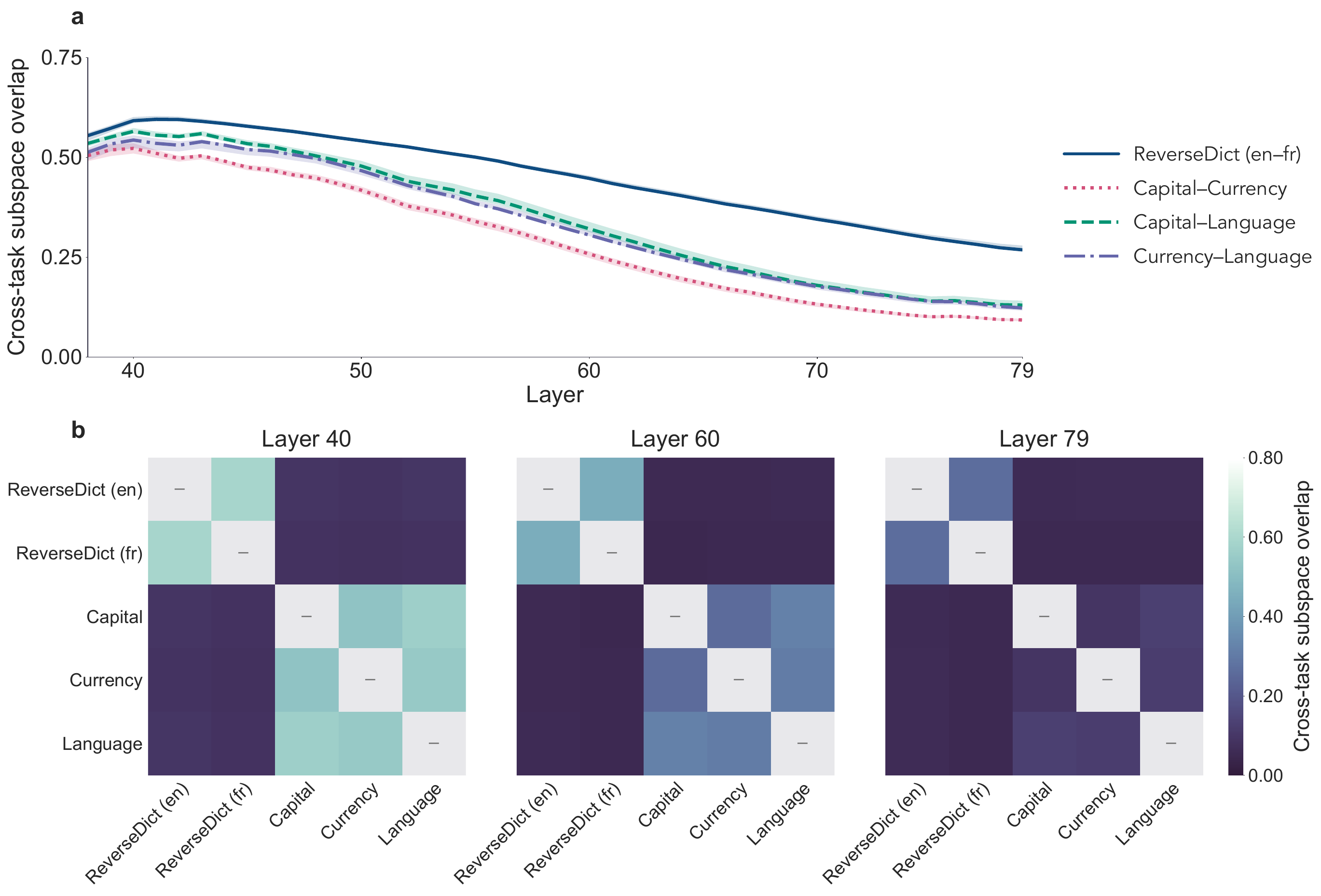}
\caption{
Cross-task overlap of GCCA-derived query subspaces decreases in later layers.
\textbf{a}, Layer-wise overlap of GCCA-derived subspaces of query-dependent activity between tasks sharing the same query inputs but requiring different outputs in Llama-3.1~70B with 24 demonstrations. Comparisons include English and French label generation from English descriptions in the reverse dictionary task and all pairwise combinations of the Country--Capital, Country--Currency, and Country--Language tasks. Subspace overlap was quantified by the cosine similarity between orthogonal projection matrices (\textit{Materials and Methods}~\ref{sec:methods-representation}). Lines show medians across five matched demonstration contexts, and shaded regions indicate pointwise 95\% bootstrap confidence intervals for the median.
\textbf{b}, Pairwise subspace overlap among all five tasks at layers~40, 60, and~79. Colors indicate median overlap across the same five contexts, with a common color scale across layers. Dashes indicate self-comparisons. Between-family comparisons involve different query populations.
}
\label{fig:cross-task-overlap-gcca-si}
\end{figure}

\end{appendices}

\end{document}